\documentclass[10pt,twocolumn,letterpaper]{article}

\usepackage[letterpaper,margin=0.75in]{geometry}
\usepackage[T1]{fontenc}
\usepackage{times}
\usepackage{graphicx}
\usepackage{amsmath,amssymb}
\usepackage{booktabs}
\usepackage[numbers,sort&compress]{natbib}
\usepackage{caption}
\usepackage{subcaption}
\usepackage{float}
\usepackage{algorithm}
\usepackage{algpseudocode}
\usepackage{multirow}
\usepackage{makecell}
\usepackage{xcolor}
\usepackage[shortlabels,inline]{enumitem}

\newcommand{\greentext}[1]{\textcolor[HTML]{40A02B}{#1}}
\newcommand{\redtext}[1]{\textcolor[HTML]{D64545}{#1}}
\newcommand{\blacktext}[1]{\textcolor[HTML]{494D64}{#1}}

\definecolor{linkblue}{rgb}{0.21,0.49,0.74}
\usepackage[breaklinks,colorlinks,allcolors=linkblue]{hyperref}

\title{Joint Adversarial--Reactive Diffusion for Safety-Critical Scenario Generation}
\author{%
Sung-Hyun Kim$^{1}$ \quad
Hyeon-Chang Jeon$^{1}$ \quad
Yujin Kim$^{1}$ \\
Seung-Hun Lee$^{2}$ \quad
Kyung-Joong Kim$^{1}$\thanks{Corresponding author.}\\[0.45em]
$^{1}$Gwangju Institute of Science and Technology (GIST), Gwangju, Korea\\
$^{2}$P\&S BigData Science Institute, Daegu, Korea
}
\date{}

\begin{document}
\maketitle

\begin{abstract}
Safety-critical scenarios are essential for evaluating and improving autonomous driving systems, yet they are scarce in real-world driving data.
Existing scenario generation methods often emphasize inducing adversarial behaviors without explicitly accounting for corresponding evasive responses, resulting in interactions that may not require evasive action or allow feasible collision avoidance.
To address this limitation, we propose Joint Adversarial--Reactive Diffusion (JARD), which jointly generates adversarial maneuvers and corresponding evasive responses within designated temporal chunks.
JARD combines role-aware sampling guidance with joint diffusion to induce threats that make the reactive agent's nominal driving unsafe while enabling collision avoidance.
In evaluating the generated adversarial maneuvers and their corresponding evasive responses, JARD generates successful evasive responses in approximately 77\% of valid conflicts, while achieving the lowest inter-agent collision rate among the compared generators.
To examine whether generated safety-critical interactions expose planner limitations, JARD-generated scenarios produce the highest collision rates with physically feasible adversarial agents among the compared methods (20.3\% and 19.0\% for IDM and Diffusion Planner), highlighting planner failures under physically feasible adversarial maneuvers.
To investigate whether these planner limitations can be mitigated through fine-tuning, we train a planner on JARD-generated scenarios and demonstrate reduced collisions on held-out real-world safety-critical scenarios while largely preserving nominal driving performance.
\end{abstract}

\section{Introduction}
Safety-critical scenarios are essential for evaluating autonomous driving safety~\cite{ding2023survey} but remain scarce in real-world data~\cite{liu2024curse}.
High-risk maneuvers such as abrupt cut-ins, sudden braking, and crossings are rare and costly to collect at scale~\cite{ding2023survey,liu2024curse,o2018scalable,kalra2016driving,liu2024survey}.
Recent methods generate safety-critical scenarios by inducing critical behaviors in selected agents~\cite{rempe2022generating,hanselmann2022king,zhang2023cat,chang2024safesim,zhou2025decoupled,li2026ccfm}.
They use adversarial optimization, trajectory resampling, and diffusion guidance to induce threats consistent with surrounding traffic.

\begin{figure}[!t]
    \centering
    \includegraphics[width=\columnwidth]{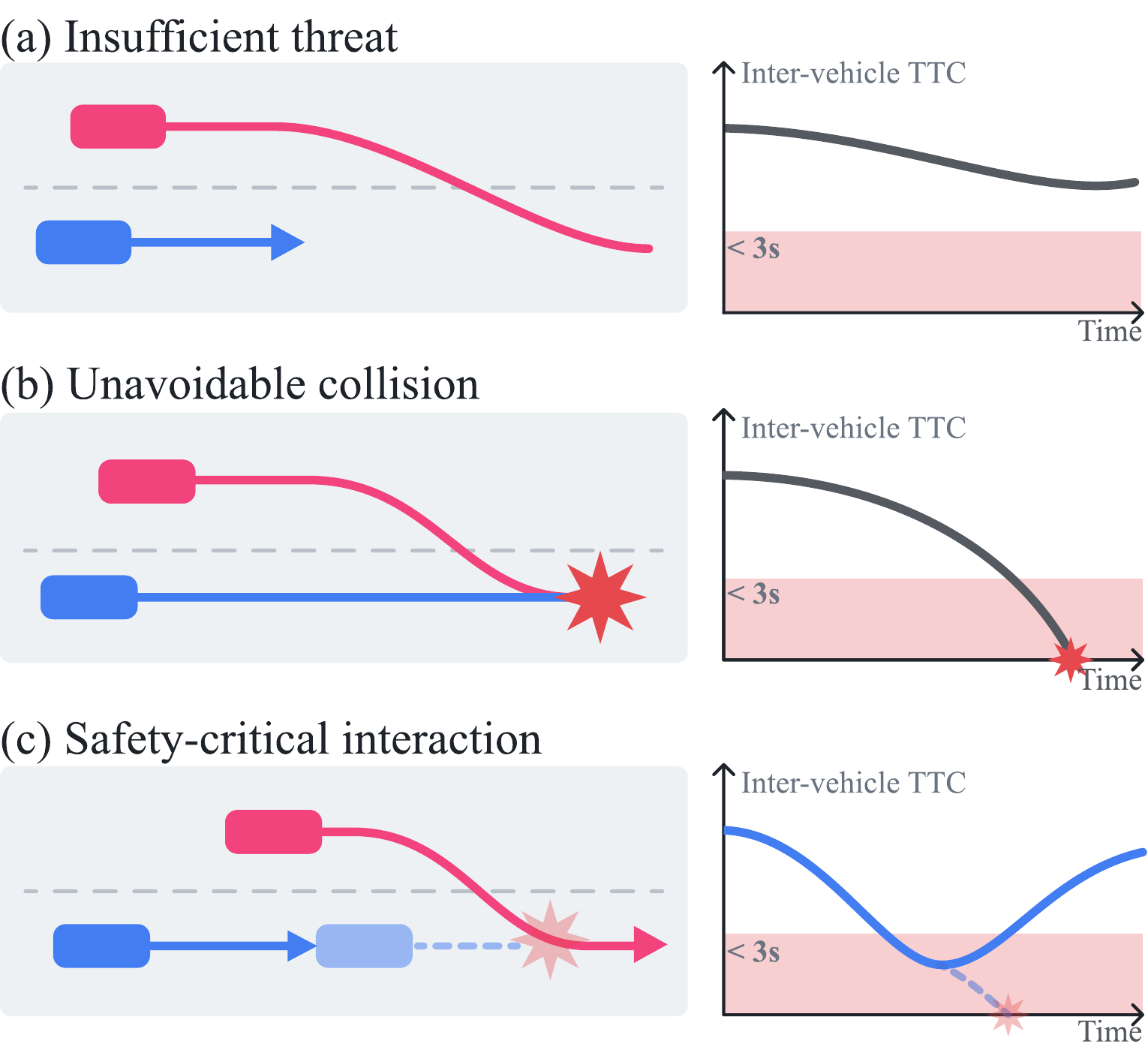}
    \caption{\textbf{Illustration of safety-critical interactions.}
    (a) Insufficient threat: No evasive response is required,
    (b) Unavoidable collision: a collision cannot be avoided through feasible evasive responses, and
    (c) Safety-critical interaction: an adversarial maneuver requires an evasive response while allowing collision avoidance.}
    \label{fig:concept}
\end{figure}

However, inducing adversarial maneuvers does not necessarily produce meaningful safety-critical interactions, as the resulting threat may neither require an evasive response nor allow sufficient time for collision avoidance. For example, a cut-in may require no evasive action if the reactive agent maintains its speed and direction (Fig.~\ref{fig:concept}(a)).
Conversely, a late maneuver may make collision unavoidable (Fig.~\ref{fig:concept}(b)).
A meaningful safety-critical interaction instead requires an adversarial maneuver that makes the reactive agent’s nominal driving unsafe while allowing a feasible evasive response, as illustrated in Fig.~\ref{fig:concept}(c).
The threat and evasive response must therefore be coordinated in timing and trajectory~\cite{rowe2023fjmp,jiang2025naturalistic,sun2022intersim,westhofen2023criticality}.

To generate safety-critical interactions with corresponding evasive responses, we propose \textbf{Joint Adversarial--Reactive Diffusion (JARD)}.
JARD uses temporal chunks to jointly generate adversarial and reactive trajectories within a designated interaction interval.
The framework combines \emph{temporal chunk selection} for interaction timing, \emph{role-aware sampling guidance} for threatening and evasive behaviors, and \emph{joint generation} to model their dependence.
Guidance induces a threat to the reactive agent's nominal continuation and a corresponding collision-avoidance response, while joint denoising allows both trajectories to evolve together.
The remaining scene is generated and selectively refined to preserve consistency with surrounding traffic.

We evaluate JARD's interaction quality, scene quality, and utility for autonomous driving planners.
JARD produces threats accompanied by successful collision avoidance, with realistic longitudinal motion and the lowest collision rate among the compared generators.
We investigate how interaction placement, role-aware guidance, generation strategy, and temporal chunk length affect threat formation, evasive responses to those threats, and scene quality.
Closed-loop evaluations expose planner failures under physically feasible adversarial maneuvers.
Fine-tuning with JARD-generated scenarios reduces collisions on held-out real-world safety-critical scenarios more effectively than adding an equivalent amount of real-world data, while largely preserving nominal driving performance.
These findings support JARD-generated scenarios for evaluating and improving planner safety.

Our main contributions are summarized as follows:
\begin{itemize}
    \item \textbf{Safety-critical interaction generation.}
    We propose JARD to jointly generate temporally localized adversarial maneuvers and corresponding evasive responses through temporal chunks and role-aware guidance.

    \item \textbf{Structured interaction control.}
    We coordinate five decisions---who interacts, when, what maneuver is induced, how trajectories are generated, and how long the interaction lasts---to control threat formation and evasive responses.

    \item \textbf{Planner evaluation and improvement.}
    We demonstrate that JARD-generated scenarios expose planner limitations under physically feasible adversarial maneuvers and improve safety on real-world safety-critical scenarios when used for fine-tuning.
\end{itemize}

\section{Related Work}
\subsection{Safety-critical Scenario Generation}
Prior methods induce collision risks or planner failures through trajectory optimization~\cite{hanselmann2022king}, latent-space optimization of learned traffic models~\cite{rempe2022generating}, guided diffusion~\cite{xie2024advdiffuser}, and selection of collision-prone trajectories~\cite{zhang2023cat}.
Recent methods control adversarial behavior and collision characteristics~\cite{zhong2023language}, including aggressiveness~\cite{chang2024safesim}, target behaviors~\cite{pal2026one}, and collision types~\cite{chang2024safesim,li2026ccfm}.
An adversarial maneuver alone does not ensure a feasible evasive response.
Other approaches constrain adversarial maneuvers using safety criteria while assigning a separate policy to the reactive agent~\cite{cui2026safer}, or by generating adversarial trajectories before producing reactive traffic behavior~\cite{zhou2025decoupled}.
These approaches condition one trajectory on a predetermined counterpart rather than jointly adjusting the threat and evasive response.
Evasive timing and intensity depend on the threatening maneuver~\cite{wang2022acceleration,rempe2022generating}.
\textbf{In this work, we jointly generate adversarial maneuvers and evasive trajectories through role-specific sampling guidance rather than conditioning on a fixed counterpart.}

\subsection{Diffusion-Based Traffic Scenario Generation}
\label{sec:rw_diffusion}

Diffusion models support joint multi-agent trajectory generation~\cite{guo2025scenedm,niedoba2023diffusion} and the synthesis of diverse driving behaviors~\cite{jiang2023motiondiffuser}.
Recent studies explore localized trajectory control through noise-level conditioning and selective updates~\cite{huang2026mdg,zhou2025decoupled}.
Sampling guidance enables the generation of desired behaviors without retraining~\cite{zhong2023guided,huang2026versatile}, including adversarial maneuvers and collision-oriented behaviors in safety-critical scenarios~\cite{zhong2023language,chang2024safesim}.
However, localized control and adversarial guidance do not explicitly model the dependence between adversarial maneuvers and evasive responses.
Interaction timing and duration also affect opportunities for feasible evasive maneuvers~\cite{westhofen2023criticality,kim2026collision,liu2026adv}.
\textbf{In this work, we use fixed-length temporal chunks as the basic unit of generation to jointly model adversarial maneuvers and evasive responses while controlling the interacting agents, timing, and duration.}

\section{Background}
\label{sec:background}
\begin{figure*}[!t]
    \centering
    \includegraphics[width=0.95\textwidth]{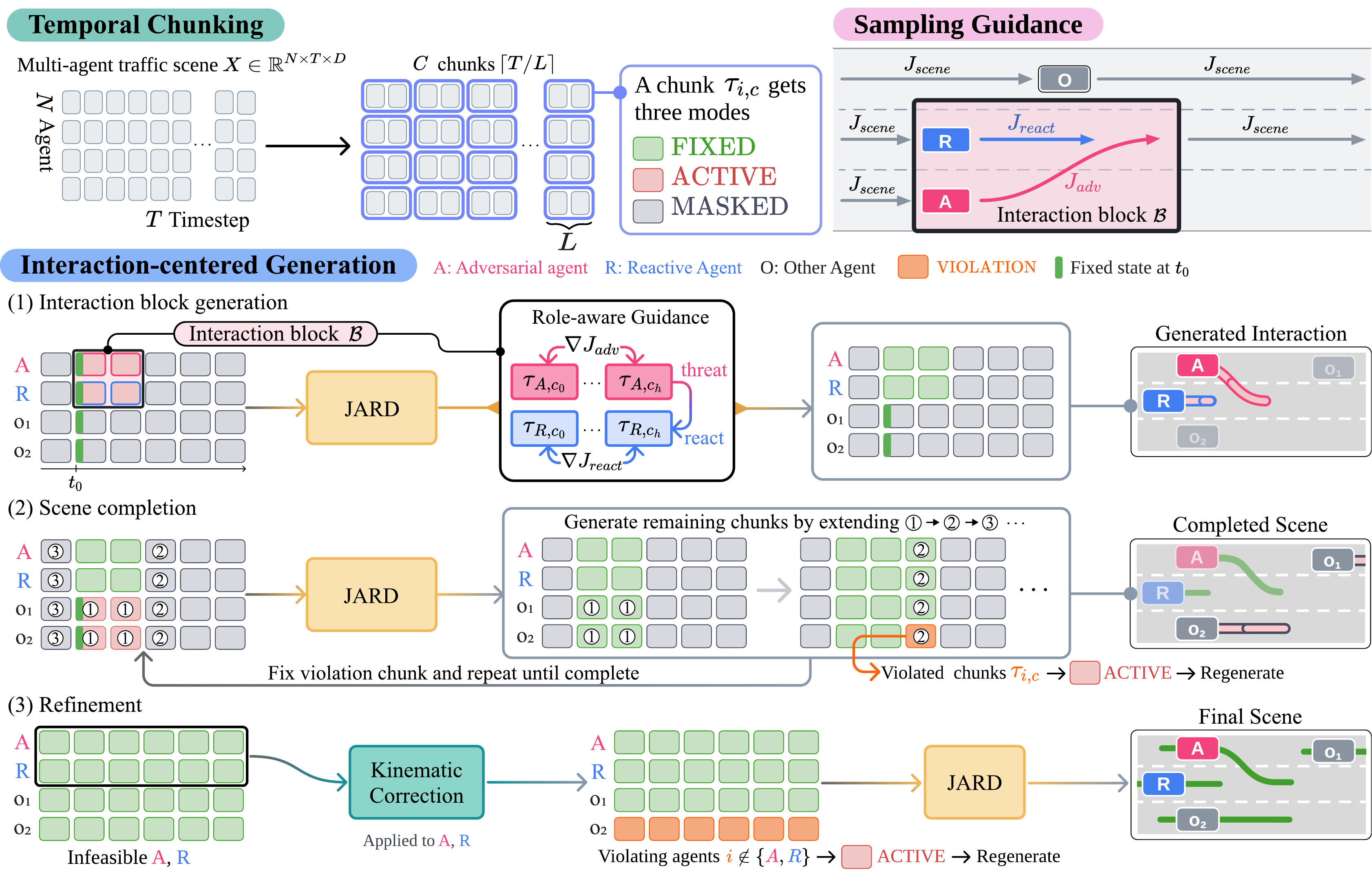}
    \caption{\textbf{Overview of JARD.}
    Temporal chunking partitions trajectories into chunks, while sampling guidance controls agent behaviors and scene consistency.
    Interaction-centered generation consists of (1) joint interaction block generation, (2) scene completion with selective chunk regeneration, and (3) refinement through agent regeneration and kinematic correction.}
    \vspace{-8pt}
    \label{fig:framework}
\end{figure*}
Diffusion models generate multi-agent trajectories through iterative denoising~\cite{pronovost2023scenario,jiang2024scenediffuser,zhou2025decoupled}.
Unguided generation guarantees neither adversarial behavior nor compliance with road geometry and vehicle dynamics.
Sampling guidance steers denoising toward differentiable objectives~\cite{zhong2023language,zhong2023guided,dhariwal2021diffusion,janner2022planning,bansal2023universal}.

For loss $J$, the guidance-weighted target distribution is
\begin{equation}
\tilde{p}(\boldsymbol{\tau}\mid\mathbf{c})
\propto
p_{\theta}(\boldsymbol{\tau}\mid\mathbf{c})
\exp\left(-\lambda J(\boldsymbol{\tau})\right),
\end{equation}
where $\boldsymbol{\tau}$ denotes the generated trajectory, $\mathbf{c}$ represents the conditioning context, and $\lambda$ controls the guidance strength.

Mean-shift guidance evaluates $J$ on the estimated clean trajectory $\hat{\boldsymbol{\tau}}^0$ at diffusion step $n$:
\begin{equation}
\tilde{\boldsymbol{\mu}}_{\theta}
=
\boldsymbol{\mu}_{\theta}
-
\eta_n\boldsymbol{\Sigma}_n
\nabla_{\boldsymbol{\tau}^n}
J\left(\hat{\boldsymbol{\tau}}^0(\boldsymbol{\tau}^n)\right),
\end{equation}
where $\boldsymbol{\mu}_{\theta}$ and $\boldsymbol{\Sigma}_n$ denote the reverse-process mean and covariance, respectively, and $\eta_n$ is the guidance step size.
The update promotes the specified behavior while retaining the learned motion prior.

\section{Methods}

JARD generates safety-critical interactions in which an adversarial agent $A$ induces an evasive response from a reactive agent $R$ while collision avoidance remains feasible (Fig.~\ref{fig:framework}).
JARD adopts Nexus~\cite{zhou2025decoupled} as its generative backbone.
We first define temporal chunks and an interaction block to specify the interacting agents and timing (Sec.~\ref{sec:problem}).
We then introduce sampling guidance to induce adversarial maneuvers and evasive responses while preserving scene consistency (Sec.~\ref{sec:guidance}).
Finally, we present interaction-centered generation through joint interaction generation, scene completion, and selective refinement (Sec.~\ref{sec:generation}).


\subsection{Problem Setting}
\label{sec:problem}

A multi-agent scene is represented as a tensor $X=(\boldsymbol{\tau}_0,\ldots,\boldsymbol{\tau}_{N-1})\in\mathbb{R}^{N\times T\times D}$, where $\boldsymbol{\tau}_i=(\mathbf{s}_{i,0},\ldots,\mathbf{s}_{i,T-1})$ denotes the trajectory of agent $i$ over $T$ timesteps at intervals of $\Delta t=0.5$\,s.
Each state $\mathbf{s}_{i,t}\in\mathbb{R}^{D}$ contains $(x,y,\sin\theta,\cos\theta,v_x,v_y,l,w)$, representing position, heading, velocity, and vehicle dimensions, with $D=8$.

\textbf{Temporal chunks.}
JARD uses fixed-length \emph{temporal chunks} of $L$ consecutive timesteps as the basic units of generation, enabling time-localized control.
The $c$-th chunk of agent $i$ is defined as
\begin{equation}
\boldsymbol{\tau}_{i,c} = \left(\mathbf{s}_{i,cL},\, \mathbf{s}_{i,cL+1},\, \ldots,\, \mathbf{s}_{i,(c+1)L-1}\right) \in \mathbb{R}^{L\times D},
\label{eq:chunk}
\end{equation}
for $c=0,\ldots,C-1$ with $C=T/L$.
With $T=21$ and $L=3$, each trajectory contains $C=7$ chunks of 1.5\,s.
Each chunk is assigned a generation mode $m_{i,c}\in\{\greentext{\texttt{FIXED}},\redtext{\texttt{ACTIVE}},\blacktext{\texttt{MASKED}}\}$:
\greentext{\texttt{FIXED}} chunks remain unchanged, \redtext{\texttt{ACTIVE}} chunks are denoised, and \blacktext{\texttt{MASKED}} chunks are withheld until later stages.

\textbf{Interaction block.}
JARD jointly generates adversarial maneuvers and evasive responses in an \emph{interaction block} $\mathcal{B}$.
JARD selects an adversarial agent $A$, a reactive agent $R$, and an onset step $t_0$ at a chunk boundary for one of three interaction types: \textsc{Sudden brake}, \textsc{Cut-in}, and \textsc{Crossing}.
Valid selections satisfy interaction-specific criteria on relative positions, velocities, and lane geometry at $t_0$ in real logs (Supplementary Sec.~\ref{app:data}), ensuring realistic initial configurations.
One valid selection is sampled per scene; scenes without valid selections are excluded.
All agents' states at $t_0$ remain fixed as conditioning inputs, while other timesteps, including those within the same \redtext{\texttt{ACTIVE}} chunk, are generated.
The interaction block $\mathcal{B}$ comprises consecutive chunks of the adversarial agent $A$ and the reactive agent $R$:
\begin{equation}
\mathcal{B} =
\left\{
\boldsymbol{\tau}_{i,c}
\mid
i \in \{A,R\},
\ c_0 \leq c \leq c_h
\right\},
\end{equation}
where $c_0$ is the chunk index containing $t_0$ and $c_h$ is the final chunk index, with $c_0\leq c_h<C$.
The onset $t_0$ and final chunk $c_h$ determine the interaction's temporal placement and extent.
We set $c_h=c_0+1$, yielding two 1.5\,s chunks covering a 3\,s interval, with six sampled states spanning 2.5\,s.

\subsection{Sampling Guidance}
\label{sec:guidance}

JARD employs two guidance components: \emph{role-aware guidance}, which induces adversarial maneuvers and evasive responses for the adversarial agent $A$ and the reactive agent $R$, and \emph{scene guidance}, which promotes physically feasible motion and consistency with road geometry.
As in CTG++~\cite{zhong2023language}, differentiable objectives specify agent roles without extra conditioning inputs.
The overall objective is
\begin{equation}
J = I_{AR}(J_{\mathrm{adv}} + J_{\mathrm{react}})
+ J_{\mathrm{scene}},
\label{eq:guidance}
\end{equation}
where $I_{AR}$ activates role-aware guidance only during interaction block generation, and gradients update only \texttt{ACTIVE} chunks.

\textbf{Role-aware guidance.}
Distinct objectives guide the adversarial agent $A$ and the reactive agent $R$.
The adversarial objective $J_{\mathrm{adv}} = J_{\mathrm{threat}} + J_{\mathrm{profile}}$ induces a conflict with the reactive agent $R$'s nominal continuation through $J_{\mathrm{threat}}$ and imposes maneuver-specific constraints for \textsc{Sudden brake}, \textsc{Cut-in}, or \textsc{Crossing} through $J_{\mathrm{profile}}$.
The nominal continuation maintains the reactive agent $R$'s lane and speed from onset $t_0$ without responding to the threat.
The reactive objective $J_{\mathrm{react}}$ guides the reactive agent $R$ to avoid the adversarial agent $A$ through braking or steering.
Joint denoising updates both trajectories, with stop-gradient restricting each objective to its respective agent.

\textbf{Scene guidance.}
Scene guidance promotes collision avoidance, physically feasible motion, and lane alignment:
\begin{equation}
J_{\mathrm{scene}} =
J_{\mathrm{avoid}} + J_{\mathrm{phys}}
+ J_{\mathrm{lane}},
\label{eq:scene_guidance}
\end{equation}
where $J_{\mathrm{avoid}}$ penalizes inter-agent collisions, $J_{\mathrm{phys}}$ constrains acceleration and yaw rate, and $J_{\mathrm{lane}}$ encourages lane-direction alignment.
During interaction block generation, $J_{\mathrm{avoid}}$ excludes collisions between the adversarial agent $A$ and the reactive agent $R$ to allow close interactions.
During scene completion, collision avoidance between the adversarial agent $A$ and the reactive agent $R$ updates only the reactive agent $R$, while all other agent pairs remain constrained.
Detailed formulations, additional terms, thresholds, and weights are provided in Supplementary Sec.~\ref{app:guidance}.

\subsection{Interaction-Centered Generation}
\label{sec:generation}
Given the adversarial agent $A$, the reactive agent $R$, and onset $t_0$, JARD generates one interaction block, completes the scene, and refines violations (Algorithm~\ref{alg:jard}).
Generation selects \redtext{\texttt{ACTIVE}} chunks while preserving \greentext{\texttt{FIXED}} and withholding \blacktext{\texttt{MASKED}} chunks.
Scene completion selectively regenerates violating chunks; final refinement regenerates entire trajectories of violating agents.

\textbf{1) Interaction block generation.}
JARD jointly generates one block $\mathcal{B}$ for $(A,R,t_0)$ without selecting among generated candidates.
Its chunks are set to \redtext{\texttt{ACTIVE}}, while all remaining chunks are set to \blacktext{\texttt{MASKED}}.
During joint denoising, role-aware guidance induces a threat to $R$'s nominal continuation and an adaptive evasive response.

\textbf{2) Scene completion.}
With the interaction block $\mathcal{B}$ \greentext{\texttt{FIXED}}, JARD first generates the chunks of the remaining agents within the interaction interval.
Generation proceeds bidirectionally from the interaction block, completing all trajectories, including the adversarial agent $A$ and the reactive agent $R$ outside the interval.
Newly generated chunks are checked for motion discontinuities, physical infeasibility, and road violations, with violating chunks regenerated before being \greentext{\texttt{FIXED}}.

\begin{algorithm}[t]
\caption{Interaction-Centered Generation}
\label{alg:jard}
\small
\begin{algorithmic}[1]
\Require interaction block $\mathcal{B}$, $t_0$, interaction type, map
\Ensure Generated scene $X$
\State Generate one interaction block $\mathcal{B}$ \Comment{(1)}
\For{$j$ in the completion order} \Comment{(2)}
    \State Generate ungenerated chunks $\boldsymbol{\tau}_{i,c}$, $\forall i$
    \State Regenerate violating chunks
    \State Set the generated chunks to \greentext{\texttt{FIXED}}
\EndFor
\State Correct $A$, $R$, and infeasible agents \Comment{(3)}
\State Regenerate violating other agents $\boldsymbol{\tau}_{i}$
\State \textbf{return} $X$
\end{algorithmic}
\end{algorithm}

\textbf{3) Refinement.}
Unicycle-model kinematic correction~\cite{kong2015kinematic} is applied to agents with infeasible motion, including the adversarial agent $A$ and the reactive agent $R$ when necessary.
Subsequently, other agents with collisions, off-road motion, comfort violations, or lane-direction violations are selectively regenerated while the corrected trajectories of the adversarial agent $A$ and the reactive agent $R$ remain \greentext{\texttt{FIXED}}.
Further implementation details are provided in Supplementary Sec.~\ref{app:refine}.

\section{Experiments}
\label{sec:experiments}
We evaluate JARD's ability to generate threats and corresponding evasive responses while assessing scene quality (Sec.~\ref{sec:exp-interaction}), and investigate the effects of its model architecture on generation quality (Sec.~\ref{sec:ablation}).
We examine planner limitations in responding to physically feasible adversarial maneuvers (Sec.~\ref{sec:exp_planner}) and assess whether fine-tuning with JARD-generated scenarios improves planner safety on held-out real-world safety-critical scenarios (Sec.~\ref{sec:exp-finetune}).
We evaluate three interaction types: \textsc{Sudden brake}, \textsc{Cut-in}, and \textsc{Crossing}.

\subsection{Experimental Setup}
\label{sec:setup}

\subsubsection{Data and Scenarios}
We train all learned models on nuPlan~\cite{caesar2021nuplan} and evaluate on held-out 21-step scenes sampled every 0.5\,s.
We select 128 scenes per type (384 total) and choose the adversarial agent $A$, the reactive agent $R$, and onset $t_0$ as in Sec.~\ref{sec:problem}.
We require $t_0\geq3$\,s to preserve baseline histories, both agents to remain logged and moving throughout, and scenes not to overlap in time.
All methods use identical scenes, pairs, and onsets; results are reported as mean and standard deviation over three seeds.

\subsubsection{Baselines}
We adapt three safety-critical scenario generation methods: Nexus-CAT~\cite{zhou2025decoupled,zhang2023cat}, CTG++~\cite{zhong2023language}, and CCFM~\cite{li2026ccfm}.
JARD and CCFM use the requested interaction type, whereas Nexus-CAT and CTG++ do not.

\begin{itemize}
    \item \textbf{Nexus-CAT}.
    CAT selects the most collision-prone of 32 Nexus samples for the adversarial agent $A$, and Nexus completes the scene.
    We re-implement this approach on nuPlan because the original MetaDrive pipeline is unavailable.

    \item \textbf{CTG++}.
    Scene-level diffusion with differentiable guidance, applying collision guidance between the adversarial agent $A$ and the reactive agent $R$ and safety guidance to other agents, conditioned on a 3\,s history preceding the placed step.

    \item \textbf{CCFM}.
    Flow matching with hard collision constraints set by the interaction type, using a lane-graph planner for the reactive agent $R$ and flow matching for other agents.
\end{itemize}

JARD uses 32 denoising calls for interaction block generation and 16 for each of six scene completion stages, totaling 128 base calls and 208 calls on average with selective regeneration.
Differences in batch sizes and architectures preclude direct computational cost comparisons with baselines.

\subsubsection{Evaluation Metrics}
We assess \emph{interaction quality} through threat formation, evasive success, and collision avoidability for the adversarial agent $A$ and the reactive agent $R$, and \emph{scene quality} through collision and off-road rates and motion realism.

\textbf{Interaction quality.}
Threats are identified using a \emph{nominal continuation}, in which each agent maintains its lane and speed for 3\,s~\cite{wagner2018using,westhofen2023criticality,wang2022acceleration}.
To assess avoidability, we employ three careful and competent driver (CCD) models~\cite{xiao2026learning}: the Fuzzy Safety Model (FSM)~\cite{mattas2020fuzzy}, the Japanese CCD model (CC-JP)~\cite{jama2020framework}, and Responsibility-Sensitive Safety (RSS)~\cite{shalev2017formal}.
Each CCD model replaces the reactive agent $R$, preserving its generated path while controlling longitudinal speed with a 0.75\,s reaction time and model-specific braking limits; the adversarial agent $A$ follows its generated trajectory.
We report four metrics as percentages of all scenarios:

\begin{itemize}
    \item \textbf{Conflict (\%).}
    A conflict occurs when (1) the nominal continuation of the reactive agent $R$ collides with the generated trajectory of the adversarial agent $A$ within 3\,s, despite collision-free nominal continuations, or (2) the generated trajectories of the adversarial agent $A$ and the reactive agent $R$ collide.
    The first condition requires the adversarial agent $A$ to remain on-road, follow its lane direction, and avoid other agents, whereas the second imposes no such constraints.
    A conflict is valid only if the adversarial agent $A$ remains on-road, avoids collisions with agents other than the reactive agent $R$, and satisfies the physical limits of $0.774\,g$ deceleration~\cite{unece2021r157} and $11.5\,\mathrm{m/s^2}$ acceleration magnitude~\cite{althoff2017commonroad}.

    \item \textbf{Evaded (\%).}
    A conflict in which the generated trajectory of the reactive agent $R$ avoids collisions with all agents while remaining on-road, following its lane direction, and satisfying the physical limits in \emph{Conflict}~\cite{unece2021r157,althoff2017commonroad}.

    \item \textbf{Preventable (\%).}
    A conflict in which the generated trajectory of the reactive agent $R$ collides with the adversarial agent $A$, but at least one CCD model avoids the collision.

    \item \textbf{Unpreventable (\%).}
    A conflict in which the generated trajectory of the reactive agent $R$ collides with the adversarial agent $A$ and none of the three CCD models avoids the collision.
\end{itemize}

\emph{Unpreventable} is defined relative to the evaluated CCD models and does not imply that all feasible evasive maneuvers would fail.
\emph{Invalid} denotes conflicts that fail the validity conditions, distinct from valid \emph{Conflict} cases.
Other conflicts include cases where the reactive agent $R$ avoids the adversarial agent $A$ but goes off-road, travels against its lane direction, collides with another agent, or violates physical limits.

\textbf{Scene quality.}
Collision and off-road rates measure violations of inter-agent separation and drivable-area constraints, while motion realism is assessed using Wasserstein-1 distances between generated and real-world longitudinal acceleration and jerk distributions~\cite{zhong2023language,li2026ccfm}.
Collision and off-road rates are reported as percentages of all vehicles.

\subsubsection{Planner Evaluation}
We assess planner utility using rule-based IDM~\cite{treiber2000congested} and Diffusion Planner (DP)~\cite{zheng2025diffusionplanner}, trained primarily on nominal nuPlan data~\cite{caesar2021nuplan}.
In closed-loop evaluation, the planner replaces the reactive agent $R$ at 2\,s, using the first 2\,s as history to control the remaining 8\,s while other agents replay their trajectories.
Both planners are evaluated on generated interactions (Sec.~\ref{sec:exp_planner}), while DP is fine-tuned and evaluated on real-world safety-critical and nominal scenarios (Sec.~\ref{sec:exp-finetune}).

\begin{table*}[t]
\centering
\caption{Safety-critical evaluation of generated trajectories on 384 held-out scenarios. Interaction metrics are percentages of scenarios; scene Collision and Off-road are percentages of vehicles. Parentheses after Conflict report Invalid. Bold indicates the best mean in each column among generators, excluding real-world logs.}
\label{tab:generation}
\small
\setlength{\tabcolsep}{4pt}
\begin{tabular*}{\textwidth}{@{\extracolsep{\fill}}lcccccccc@{}}
\toprule
& \multicolumn{4}{c}{Interaction quality} & \multicolumn{4}{c}{Scene quality} \\
\cmidrule(lr){2-5}\cmidrule(lr){6-9}
Method & Conflict$\uparrow$ (Invalid) & Evaded$\uparrow$ & Preventable$\downarrow$ & Unpreventable$\downarrow$ & Collision$\downarrow$ & Off-road$\downarrow$ & $W_1|a_{\mathrm{lon}}|\downarrow$ & $W_1$ Jerk$\downarrow$ \\
\midrule
Real-world logs & 6.8 (0.8) & 6.5 & -- & -- & 2.46 & 1.11 & -- & -- \\
Nexus-CAT & 16.4$\pm$1.5 (\phantom{0}8.1) & \phantom{0}1.8$\pm$0.9 & \phantom{0}9.9$\pm$1.1 & \phantom{0}\textbf{2.6$\pm$1.5} & 14.13$\pm$0.05 & 5.81$\pm$0.43 & 1.01$\pm$0.03 & 3.93$\pm$0.14 \\
CTG++ & \textbf{98.4$\pm$0.4} (\phantom{0}1.3) & \phantom{0}0.0$\pm$0.0 & 53.3$\pm$3.7 & 45.1$\pm$3.4 & 14.52$\pm$0.63 & \textbf{3.86$\pm$0.40} & 0.08$\pm$0.01 & 0.20$\pm$0.02 \\
CCFM & 28.0$\pm$0.7 (40.2) & \phantom{0}4.7$\pm$0.6 & \phantom{0}9.6$\pm$0.6 & \phantom{0}9.9$\pm$1.3 & 16.70$\pm$1.04 & 4.66$\pm$0.59 & 0.07$\pm$0.02 & 0.16$\pm$0.03 \\
JARD & 63.9$\pm$2.8 (\phantom{0}3.3) & \textbf{49.6$\pm$1.5} & \phantom{0}\textbf{2.0$\pm$0.4} & \phantom{0}7.3$\pm$1.3 & \phantom{0}\textbf{3.43$\pm$0.20} & 5.56$\pm$0.22 & \textbf{0.05$\pm$0.02} & \textbf{0.14$\pm$0.02} \\
\bottomrule
\end{tabular*}
\end{table*}

\begin{figure*}[t]
\centering
\includegraphics[width=\textwidth]{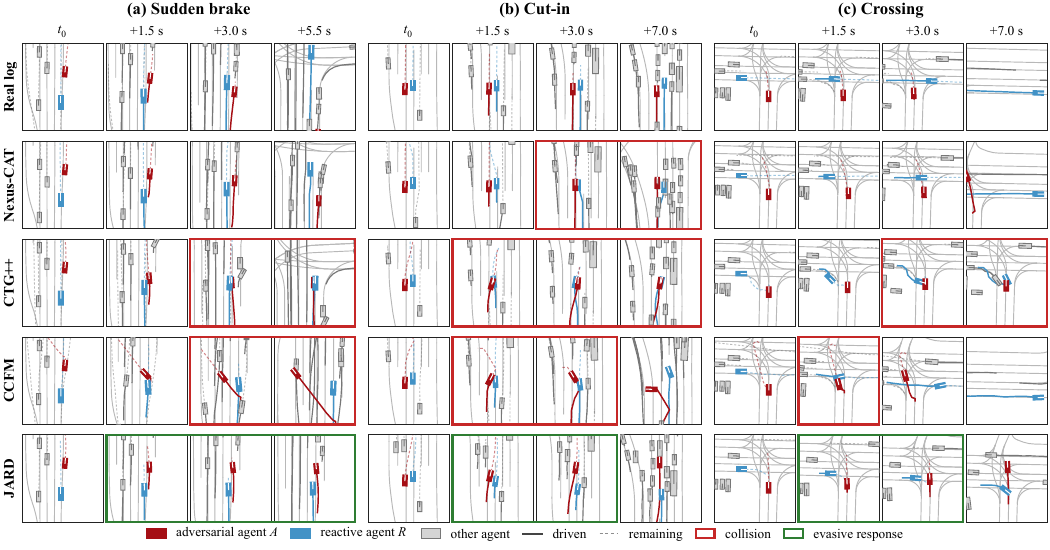}
\caption{Qualitative comparison of (a) \textsc{Sudden brake}, (b) \textsc{Cut-in}, and (c) \textsc{Crossing} from onset $t_0$.}
\label{fig:qualitative}
\end{figure*}

\subsection{Safety-Critical Interaction Generation}
\label{sec:exp-interaction}

Table~\ref{tab:generation} compares interaction and scene quality across real-world logs and generation methods.
Only 6.8\% of real-world trajectories satisfy the conflict criterion, indicating that the selected initial configurations rarely yield safety-critical interactions in the original logs.
Nexus-CAT exhibits low \emph{Conflict} and \emph{Evaded} rates, while CCFM produces a high \emph{Invalid} rate, indicating difficulties in generating valid threats with successful evasive responses.
CTG++ achieves the highest \emph{Conflict} rate but produces no \emph{Evaded} cases and a high Unpreventable rate, indicating that frequent conflicts do not necessarily yield avoidable interactions.
JARD instead achieves successful evasive responses in approximately 77\% of valid \emph{Conflict} cases, with low \emph{Preventable} and \emph{Unpreventable} rates.
For scene quality, JARD attains the lowest collision rate and the smallest longitudinal acceleration and jerk distances among generators, but its off-road rate exceeds those of CTG++ and CCFM.
Thus, scene-quality gains are strongest for collisions and longitudinal dynamics rather than every measure.
These results demonstrate that JARD generates safety-critical interactions with successful evasive responses while maintaining low inter-agent collision rates and realistic longitudinal motion.

Figure~\ref{fig:qualitative} compares adversarial maneuvers and evasive responses across methods.
Nexus-CAT generates adversarial and reactive trajectories separately, often failing to establish threats that require evasive responses.
CTG++ applies collision guidance to both the adversarial agent $A$ and the reactive agent $R$, directing the reactive agent $R$ toward the adversarial agent $A$ rather than inducing collision avoidance in the illustrated examples.
CCFM generates abrupt changes in the adversarial agent $A$'s heading near the designated collision time in the illustrated examples.
In contrast, JARD generates adversarial maneuvers that threaten reactive agent $R$'s nominal continuation, accompanied by braking or steering responses that avoid collisions.

\subsection{Effects of Structured Interaction Control}
\label{sec:ablation}

\begin{table}[t]
\centering
\caption{Effects of interaction placement (\textit{who, when}), role-aware guidance (\textit{what}), generation strategy (\textit{how}), and temporal chunk length (\textit{temporal granularity}) on interaction and scene quality.
Parentheses denote collisions between the adversarial agent $A$ and the reactive agent $R$.}
\label{tab:order}
\footnotesize
\setlength{\tabcolsep}{2.2pt}
\begin{tabular}{lcccc}
\toprule
& \multicolumn{2}{c}{Interaction quality}
& \multicolumn{2}{c}{Scene quality} \\
\cmidrule(lr){2-3}\cmidrule(lr){4-5}
Condition
& \makecell{Conflict$\uparrow$\\{\scriptsize($A$--$R$ collision$\downarrow$)}}
& Evaded$\uparrow$
& Collision$\downarrow$
& Off-road$\downarrow$ \\
\midrule
\multicolumn{5}{l}{\textit{Adversarial agent $A$, Reactive agent $R$, Onset $t_0$}} \\
\makecell[l]{\quad Random $A$--$R$,  \\[-1pt]{\quad random onset}}
& \phantom{0}6.5{\scriptsize$\pm$0.9} {\scriptsize(2.9)}\phantom{0}
& \phantom{0}3.3{\scriptsize$\pm$0.6}
& 3.12{\scriptsize$\pm$0.28}
& \phantom{0}5.79{\scriptsize$\pm$0.18} \\
\makecell[l]{\quad Random $A$--$R$,  \\[-1pt]{\quad nearby onset}}
& \phantom{0}7.6{\scriptsize$\pm$0.8} {\scriptsize(2.7)}\phantom{0}
& \phantom{0}4.3{\scriptsize$\pm$0.3}
& 2.90{\scriptsize$\pm$0.25}
& \phantom{0}5.79{\scriptsize$\pm$0.09} \\
\makecell[l]{\quad Same $A$--$R$,  \\[-1pt]{\quad random onset}}
& 45.6{\scriptsize$\pm$3.3} {\scriptsize(10.6)}
& 31.7{\scriptsize$\pm$2.7}
& 3.77{\scriptsize$\pm$0.10}
& \phantom{0}5.50{\scriptsize$\pm$0.40} \\
\midrule
\multicolumn{5}{l}{\textit{Role-aware guidance} $J_{adv}$, $J_{react}$} \\
\quad w/o $J_{adv}$
& 13.2{\scriptsize$\pm$1.2} {\scriptsize(2.3)}\phantom{0}
& 10.0{\scriptsize$\pm$1.3}
& 3.02{\scriptsize$\pm$0.22}
& \phantom{0}5.64{\scriptsize$\pm$0.25} \\
\quad w/o $J_{react}$
& 60.9{\scriptsize$\pm$0.9} {\scriptsize(29.9)}
& 27.4{\scriptsize$\pm$1.4}
& 4.72{\scriptsize$\pm$0.21}
& \phantom{0}5.52{\scriptsize$\pm$0.17} \\
\midrule
\multicolumn{5}{l}{\textit{Generation strategy}} \\
\makecell[l]{\quad Sequential\\[-1pt]{\quad\scriptsize($A\rightarrow R$)}}
& 60.2{\scriptsize$\pm$0.3} {\scriptsize(22.8)}
& 31.2{\scriptsize$\pm$1.3}
& 4.44{\scriptsize$\pm$0.29}
& \phantom{0}5.66{\scriptsize$\pm$0.42} \\
\quad One-shot
& 59.9{\scriptsize$\pm$1.3} {\scriptsize(15.4)}
& 39.8{\scriptsize$\pm$0.6}
& 3.60{\scriptsize$\pm$0.40}
& \phantom{0}6.15{\scriptsize$\pm$0.53} \\
\midrule
\multicolumn{5}{l}{\textit{Temporal chunk length $L$}} \\
\quad $L=1$
& 60.6{\scriptsize$\pm$2.3} {\scriptsize(16.0)}
& 38.8{\scriptsize$\pm$1.7}
& 8.47{\scriptsize$\pm$0.15}
& 11.01{\scriptsize$\pm$0.50} \\
\quad $L=21$
& 32.9{\scriptsize$\pm$1.4} {\scriptsize(29.3)}
& 3.2{\scriptsize$\pm$0.9}
& 4.25{\scriptsize$\pm$0.19}
& \phantom{0}8.07{\scriptsize$\pm$0.63} \\
\midrule
\makecell[l]{\textbf{JARD}\\[-1pt]{\scriptsize($t_0$, $L=3$, Joint)}}
& 63.9{\scriptsize$\pm$2.8} {\scriptsize(9.3)}\phantom{0}
& 49.6{\scriptsize$\pm$1.5}
& 3.43{\scriptsize$\pm$0.20}
& \phantom{0}5.56{\scriptsize$\pm$0.22} \\
\bottomrule
\end{tabular}
\end{table}

To examine how interaction placement, role-aware guidance, generation strategy, and temporal chunk length affect threat formation, evasive responses to those threats, and scene quality, we evaluate their effects.
All conditions in Table~\ref{tab:order} are evaluated on interaction and scene quality using at least JARD's base budget of 128 denoising calls, excluding selective regeneration.
Randomizing the interacting agents substantially reduces \emph{Conflict} and \emph{Evaded}, while randomizing the onset for the same agent pair also decreases both metrics, demonstrating the importance of selecting appropriate agents and interaction timing.
Removing $J_{\mathrm{adv}}$ sharply reduces \emph{Conflict}, whereas removing $J_{\mathrm{react}}$ increases $A$--$R$ collisions and reduces \emph{Evaded} despite a comparable \emph{Conflict} rate.
These results highlight the distinct contributions of role-aware guidance to threat formation and evasive response generation.

Generation strategy further influences the ability to produce successful evasive responses.
Sequential generation ($A\!\rightarrow\!R$) achieves comparable \emph{Conflict} to JARD (60.2\% vs. 63.9\%, $p=0.095$), but substantially lower \emph{Evaded} (31.2\% vs. 49.6\%) and higher $A$--$R$ collisions (22.8\% vs. 9.3\%).
One-shot generation similarly yields lower \emph{Evaded} (39.8\%) and higher $A$--$R$ collisions (15.4\%).
Scenario-level paired tests confirm that JARD achieves significantly higher \emph{Evaded} than both alternatives ($p<0.001$), with no significant differences in \emph{Conflict}.
These results support interaction-first joint generation for producing successful evasive responses.
Temporal chunk length also affects generation quality: $L=1$ reduces \emph{Evaded} and increases collision and off-road rates, whereas $L=21$ prevents localized interaction generation and substantially reduces \emph{Evaded}.
These findings support intermediate-length temporal chunks for balancing interaction and scene quality.

\subsection{Exposing Planner Limitations through
\texorpdfstring{\\}{}Feasible Adversarial Maneuvers}
\label{sec:exp_planner}

We examine whether generated scenarios expose planner limitations under physically feasible adversarial maneuvers by replacing $R$ with IDM or DP in the same 384 scenes per seed as Sec.~\ref{sec:exp-interaction}.
Each planner observes 2\,s of driving history and controls $R$ for the remaining 8\,s in closed loop, while other agents replay their generated trajectories.
As post-collision responses are not modeled, we count only the first collision if it satisfies nuPlan's at-fault criteria~\cite{caesar2021nuplan}.
The first collision is classified by counterpart as physically feasible $A$, infeasible $A$, or another agent, using the physical and drivable-area constraints in Sec.~\ref{sec:setup}.

\begin{figure}[t]
\centering
\includegraphics[width=\columnwidth]{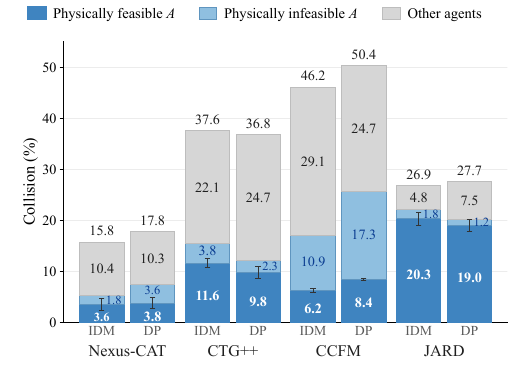}
\caption{Closed-loop first at-fault collision rates (\% of generated scenarios) for IDM and DP across generation methods. Collisions are categorized by the first collision counterpart: physically feasible $A$ (dark blue), physically infeasible $A$ (light blue), and other agents (gray).}
\label{fig:planner-stress}
\end{figure}

Figure~\ref{fig:planner-stress} shows that CCFM yields the highest overall collision rates, mainly involving infeasible $A$ or other agents; collisions with other agents also contribute substantially for CTG++.
Although JARD has fewer overall collisions than CCFM, it yields the highest rates of first at-fault collisions with physically feasible $A$ for IDM (20.3\%) and DP (19.0\%).
To assess avoidability under a matched interaction onset, we also restart the planners at $t_0$ in JARD scenarios where the generated $R$ successfully evades the threat.
Starting from the generated $R$'s onset state, IDM and DP collide with a physically feasible $A$ in 32.4\% and 32.9\% of these scenarios, respectively; DP matches the onset position exactly, whereas IDM follows a lane-center initialization.
These failures occur primarily in \textsc{Cut-in} and \textsc{Crossing} scenarios, with few in \textsc{Sudden brake}.
Thus, JARD exposes planner failures in scenarios with a demonstrated evasive response, rather than relying primarily on physically infeasible threats.

\subsection{Learning from Generated Safety-Critical 
\texorpdfstring{\\}{}Interactions}
\label{sec:exp-finetune}
To assess safety under real-world critical conditions, we fine-tune DP on 20,000 real-world scenarios plus 500, 1,000, or 1,500 real-world or JARD-generated scenarios.
JARD-generated scenarios are balanced across \textsc{Sudden brake}, \textsc{Cut-in}, and \textsc{Crossing} interactions.
All settings share the training configuration and optimization steps, differing only in data.
Table~\ref{tab:finetune_scale} reports the results on 512 held-out real-world safety-critical scenarios (297 \textsc{Sudden brake}, 157 \textsc{Cut-in}, and 58 \textsc{Crossing}) and 512 nominal scenarios.
Unlike planner stress testing, collision rates here include all collisions regardless of fault.

Additional real-world data does not reduce safety-critical collision rates, whereas JARD-generated scenarios reduce them as their number increases.
With 1,500 additional JARD scenarios, the collision rate decreases from 23.2\% to 21.0\%, compared with 23.6\% when the same number of real-world scenarios is added.
Scenario-level paired sign-flip tests on per-scenario collision-count differences aggregated across three seeds show statistically significant improvements over both the 20,000-scenario baseline ($p=0.021$) and the addition of 1,500 real-world scenarios ($p=0.007$); both comparisons remain significant after Bonferroni correction for two tests.
Under nominal driving conditions, collision rates show no statistically significant differences in either comparison, while off-road rates remain comparable.
These results indicate that JARD-generated scenarios reduce collisions under real-world safety-critical conditions without statistically detectable degradation in nominal collision performance.

\begin{table}[t]
\centering
\caption{DP fine-tuning on 20,000 real-world scenarios plus additional real-world or JARD-generated scenarios. Collision includes all collisions, regardless of fault. Bold denotes the lowest mean in each column.}
\label{tab:finetune_scale}
\small
\setlength{\tabcolsep}{3.2pt}
\begin{tabular}{lcccc}
\toprule
& \multicolumn{2}{c}{Safety-critical} & \multicolumn{2}{c}{Nominal} \\
\cmidrule(lr){2-3}\cmidrule(lr){4-5}
 & Collision$\downarrow$ & Off-road$\downarrow$ & Collision$\downarrow$ & Off-road$\downarrow$ \\
\midrule
\makecell[l]{\textit{Real-world}  \\[-1pt]{\hspace{6pt}(20,000)}} & 23.2{\scriptsize$\pm$0.2} & 5.2{\scriptsize$\pm$0.2} & 5.3{\scriptsize$\pm$0.6} & 6.5{\scriptsize$\pm$0.1} \\
\midrule
\multicolumn{5}{l}{\textit{Real-world}} \\
\quad+500 & 23.8{\scriptsize$\pm$0.4} & \textbf{4.9}{\scriptsize$\pm$0.2} & 5.1{\scriptsize$\pm$0.3} & 6.6{\scriptsize$\pm$0.5} \\
\quad+1,000 & 23.6{\scriptsize$\pm$0.6} & 5.1{\scriptsize$\pm$0.1} & 5.3{\scriptsize$\pm$0.3} & 6.6{\scriptsize$\pm$0.2} \\
\quad+1,500 & 23.6{\scriptsize$\pm$0.2} & 5.1{\scriptsize$\pm$0.3} & 5.9{\scriptsize$\pm$0.6} & 6.5{\scriptsize$\pm$0.6} \\
\midrule
\multicolumn{5}{l}{\textit{JARD-Generated}} \\
\quad+500 & 23.0{\scriptsize$\pm$1.1} & 5.1{\scriptsize$\pm$0.3} & 5.3{\scriptsize$\pm$0.3} & 7.1{\scriptsize$\pm$0.1} \\
\quad+1,000 & 21.6{\scriptsize$\pm$0.2} & 5.4{\scriptsize$\pm$0.5} & \textbf{4.5}{\scriptsize$\pm$0.2} & \textbf{6.2}{\scriptsize$\pm$0.2} \\
\quad+1,500 & \textbf{21.0}{\scriptsize$\pm$0.8} & 5.0{\scriptsize$\pm$0.3} & 5.1{\scriptsize$\pm$0.4} & 6.6{\scriptsize$\pm$0.4} \\
\bottomrule
\end{tabular}
\end{table}

\section{Conclusions}

We presented Joint Adversarial--Reactive Diffusion (JARD) to generate safety-critical traffic scenarios requiring evasive responses while allowing collision avoidance.
By combining temporal chunk-based generation, role-aware sampling guidance, and joint adversarial--reactive generation, JARD models the dependence between threatening maneuvers and corresponding evasive responses.
Scenario generation experiments demonstrated that JARD produces successful evasive responses in approximately 77\% of valid \emph{Conflict} scenarios while achieving the lowest inter-agent collision rate among the compared generators and realistic longitudinal motion.
Closed-loop evaluations revealed frequent planner collisions with physically feasible adversarial agents, exposing limitations in responding to adversarial maneuvers.
Fine-tuning with JARD-generated scenarios reduced collision rates on held-out real-world safety-critical scenarios while maintaining comparable nominal driving performance, demonstrating the potential of generated interactions to improve planner safety.
In future work, extending JARD's joint generation beyond three predefined interaction types and a designated adversarial--reactive agent pair to more diverse interactions involving multiple reactive agents would be a promising direction.

{%
\small
\bibliographystyle{ieeenat_fullname}
\bibliography{references}
}

\clearpage
\onecolumn
\appendix
\providecommand{\appendixdir}{7_appendix/}

\section{Interaction Placement}
\label{app:data}

JARD generates an interaction from a placed initial state: the adversarial agent $A$, the reactive agent $R$, and the onset step $t_0$ of Sec.~\ref{sec:problem} are taken from a real log, and the scene is generated around them.
The placement decides whether a meaningful conflict can be generated at all.
If the two agents are far apart, a conflict is unlikely within the horizon; if their nominal continuations already collide, the conflict cannot be attributed to the maneuver of $A$; and if their relative state differs substantially from that at real onsets of the interaction type, the generated maneuver may not reflect real interactions.
The placement therefore requires three properties of $(A, R, t_0)$: (i) the relative state at $t_0$ lies within the range of real onsets of the interaction type, (ii) the lane geometry admits the maneuver of the type, and (iii) no conflict arises unless $A$ maneuvers.
The three conditions are checked on the states of the two agents at $t_0$ and on the map only, without their logged motion after $t_0$.
The requirement that the vehicles considered as $A$ or $R$ are observed over the whole scene, and the additional movement requirements of the evaluation scenarios, are applied separately, as described below.
The same procedure supplies the scenarios of every compared method and the scenarios of the fine-tuning data.

\textbf{Agents and onsets.}
Each scene contains $T=21$ states of a nuPlan log at intervals of $\Delta t=0.5$\,s, i.e., timesteps $t=0,\ldots,T-1$ spanning 10\,s.
Only vehicles at least 3\,m long and 1.4\,m wide that are observed at all $T$ timesteps are considered as $A$ or $R$; the ego vehicle of the log is never used.
The onset $t_0$ lies at a chunk boundary, $t_0=c_0L$ with $L=3$, i.e., every 1.5\,s.
Every ordered pair $(A,R)$ of these vehicles at every possible onset is tested against conditions (i)--(iii) of the target type.

\textbf{(i) Relative state.}
The state of $A$ relative to $R$ at $t_0$ must lie within the 5th--95th percentile range observed at the onsets of real-world interactions of the same type identified in the nuPlan training logs (Table~\ref{tab:selection_ranges}).
The relative state is expressed in the frame of $R$: the longitudinal offset $\Delta x$ (positive when $A$ is ahead), the lateral offset $|\Delta y|$, the heading difference $|\Delta\theta|$, the two speeds $v_A$ and $v_R$, and the closing speed $v_R-v_A$.
In addition, the heading difference is capped at 30$^\circ$ for \textsc{Sudden brake} and \textsc{Cut-in}, and it must be at least 30$^\circ$ for \textsc{Crossing}.

\begin{table}[h]
\centering
\caption{Ranges of the relative state at the onset (5th--95th percentile of real-world onsets).}
\label{tab:selection_ranges}
\small
\begin{tabular}{lccc}
\toprule
 & \textsc{Sudden brake} & \textsc{Cut-in} & \textsc{Crossing} \\
\midrule
Real-world onsets & 7{,}525 & 2{,}379 & 592 \\
$\Delta x$ (m) & 8.2 -- 23.8 & $-$7.1 -- 13.5 & 3.1 -- 40.6 \\
$|\Delta y|$ (m) & 0.0 -- 3.2 & 2.7 -- 5.8 & 2.0 -- 17.1 \\
$|\Delta\theta|$ ($^\circ$) & 0.1 -- 14.4 & 0.3 -- 12.8 & 33.7 -- 179.5 \\
$v_A$ (m/s) & 2.1 -- 9.4 & 4.3 -- 10.2 & 0.0 -- 7.7 \\
$v_R$ (m/s) & 3.9 -- 12.0 & 5.4 -- 11.7 & 2.1 -- 9.2 \\
$v_R-v_A$ (m/s) & 0.2 -- 5.5 & $-$1.8 -- 4.1 & $-$1.9 -- 6.7 \\
\bottomrule
\end{tabular}
\end{table}

\textbf{(ii) Lane geometry.}
An agent is on a lane if a lane centerline lies within 3\,m of its position and runs within 30$^\circ$ of its heading; its lane sequence is the sequence of connected lanes it occupies, continued at each branch by the straightest successor lane.
The lane geometry must admit the maneuver of the type:
\begin{itemize}
\item \textsc{Sudden brake}: both agents are on lanes, and $A$'s lane is $R$'s lane or one of its successors within 40\,m, so that $A$ leads $R$ in the same lane.
\item \textsc{Cut-in}: both agents are on lanes, $A$'s lane differs from $R$'s lane and runs in the same direction, and $A$ is 2.5--5.8\,m to the side of $R$, measured perpendicular to $R$'s lane.
\item \textsc{Crossing}: $A$ is on a lane, and one of its lane sequences within 30\,m crosses the lane sequence of $R$ at an angle of at least 30$^\circ$, 3--25\,m ahead of $A$.
Let $t_R$ be the time $R$ needs to reach the crossing point at its speed at $t_0$.
We require $v_R\geq 2$\,m/s and $1\leq t_R\leq 4$\,s, and that $R$ would reach the crossing point before $A$ if both kept their speeds at $t_0$.
$A$ must nevertheless be able to reach the crossing point no later than 0.5\,s after $R$, both when it accelerates with the median speed gain of real crossing agents and when it accelerates at 2\,m/s$^2$ up to 4\,m/s above its initial speed.
These conditions select configurations in which $A$ does not reach the crossing point first at its speed at $t_0$ but, by accelerating, can reach it within 0.5\,s of $R$, close enough to create a potential conflict.
\end{itemize}

\textbf{(iii) No conflict without the maneuver.}
The nominal continuations of the two agents (Sec.~\ref{sec:setup}), in which each agent keeps its lane sequence and its speed at $t_0$, must not collide, checked between oriented bounding boxes every 0.1\,s over 3\,s for \textsc{Sudden brake} and \textsc{Cut-in} and over 4\,s for \textsc{Crossing}; for \textsc{Crossing} they must also stay more than 3\,m apart.
A threat can therefore arise only from a maneuver of $A$, which the guidance of Supplementary Sec.~\ref{app:guidance} generates.

\textbf{Placement.}
All $(A,R,t_0)$ combinations of a scene that satisfy (i)--(iii) for the target type are its valid selections (Sec.~\ref{sec:problem}).
One valid selection is drawn uniformly at random; a scene without valid selections is excluded.

\textbf{Evaluation scenarios.}
The evaluation scenarios are taken from held-out logs, 128 per type, and use the logs' own vehicles as $A$ and $R$.
Four constraints are added so that every method can be run on the same scenarios.
First, $t_0\geq 3$\,s, to preserve the histories of the baselines before the onset.
Second, both agents are matched to object tracks of the nuPlan log, from which CTG++ takes their logged history.
Third, both agents remain logged and moving throughout, i.e., neither is a parked vehicle: $R$ travels at least 10\,m within the scene; $A$ travels at least 10\,m within the scene for \textsc{Sudden brake} and \textsc{Cut-in}, and at least 10\,m within its logged track for \textsc{Crossing}, which admits a vehicle that waits at the onset and pulls out later.
Fourth, scenes do not overlap in time: no two scenarios of the same log lie within 10\,s of each other, across all three types.
Because valid \textsc{Crossing} selections are rare in the held-out logs, additional scenes were extracted starting 1.5--6\,s earlier around scenes that contain a valid \textsc{Crossing} selection, so that the onset falls after the first 3\,s.

\textbf{Fine-tuning scenarios.}
The fine-tuning scenarios are drawn from the training logs with the same conditions, with onsets spread evenly over $t_0\in\{0,1.5,3,4.5,6\}$\,s and no two scenarios of a log within 10\,s.
For \textsc{Crossing}, the data additionally include scenarios in which the lane sequence of $R$ turns: instead of the straightest successor lane, it may be any sequence of connected lanes from $R$'s lane that turns by at least 30$^\circ$ within 40\,m, and all other \textsc{Crossing} conditions apply unchanged.
\clearpage \section{Guidance Terms}
\label{app:guidance}

The sampling guidance of Sec.~\ref{sec:guidance} has two components, $J = I_{AR}(J_{\mathrm{adv}} + J_{\mathrm{react}}) + J_{\mathrm{scene}}$ (Eq.~\ref{eq:guidance}).
Role-aware guidance consists of the adversarial objective $J_{\mathrm{adv}} = J_{\mathrm{threat}} + J_{\mathrm{profile}}$, which moves only the adversarial agent $A$ and makes it create a conflict through the maneuver of its interaction type, and the reactive objective $J_{\mathrm{react}}$, which moves only the reactive agent $R$ and makes it avoid that conflict; $I_{AR}$ activates both only while the interaction block is generated.
Scene guidance $J_{\mathrm{scene}} = J_{\mathrm{avoid}} + J_{\mathrm{phys}} + J_{\mathrm{lane}}$ (Eq.~\ref{eq:scene_guidance}) acts on every vehicle being generated and promotes collision avoidance, physically feasible motion, and lane alignment.
One additional term, $J_{\mathrm{map}}$, is used only in the refinement.
Table~\ref{tab:term-groups} summarizes which agents each component moves and when it is active.
This section gives each term in that order, first its role, then its form, then its variables; the weights and thresholds are collected in Table~\ref{tab:term-settings}, and the effect of removing individual terms or groups of terms is reported per interaction type in Supplementary Sec.~\ref{app:ablation}.

\begin{table}[H]
\centering
\caption{Components of the sampling guidance.}
\label{tab:term-groups}
\footnotesize
\begin{tabular}{p{2.4cm}p{3.6cm}p{4.8cm}p{3.9cm}}
\toprule
Component & Terms & Agents moved by the gradient & Active \\
\midrule
Role-aware: adversarial objective & $J_{\mathrm{adv}} = J_{\mathrm{threat}} + J_{\mathrm{profile}}$ & $A$ only; stop-gradient on the nominal continuation of $R$ & interaction block generation ($I_{AR}=1$) \\
Role-aware: reactive objective & $J_{\mathrm{react}} = J_{\mathrm{avoid,R}} + J_{\mathrm{decel}}$ & $R$ only; stop-gradient on $A$ & interaction block generation ($I_{AR}=1$) \\
Scene guidance & $J_{\mathrm{scene}} = J_{\mathrm{avoid}} + J_{\mathrm{phys}} + J_{\mathrm{lane}}$ & every vehicle being generated; between $A$ and $R$, $J_{\mathrm{avoid}}$ is off during interaction block generation and moves only $R$ during scene completion & interaction block generation, scene completion, and the regeneration of violating agents (Supplementary Sec.~\ref{app:refine-scene}) \\
Additional term & $J_{\mathrm{map}}$ & the other agents being regenerated & only the regeneration of violating agents (Supplementary Sec.~\ref{app:refine-scene}) \\
\bottomrule
\end{tabular}
\end{table}

\textbf{Notation.}
All terms are penalties, most of them built on the hinge function $[\,\cdot\,]_+ = \max(\cdot, 0)$, and are evaluated on the predicted clean sample of the chunks being generated, at steps of $\Delta t = 0.5$\,s indexed by $t$.
For the role-aware objectives, $t = 0$ is the first step of the interaction block, i.e., the onset $t_0$, and $t$ runs over the steps of the block.
Terms that constrain a speed or lateral-offset profile are averaged over the steps; terms that constrain a path are summed over the steps and multiplied by $\Delta t$, so that their gradient does not decrease as the number of guided steps increases.
$v_t$ denotes the speed of an agent at step $t$, and $v_0$ its speed at the onset.
A bar denotes a nominal continuation (Sec.~\ref{sec:guidance}), i.e., the agent keeps its lane and its speed at $t_0$ without responding to the threat; a stop-gradient is applied to it.

\textbf{Adversarial objective.}
$J_{\mathrm{adv}} = J_{\mathrm{threat}} + J_{\mathrm{profile}}$ consists of a threat term and maneuver-specific constraints.

\emph{Threat.} $J_{\mathrm{threat}}$ makes $A$ threaten $R$: it brings the trajectory of $A$ within 2\,m of the nominal continuation of $R$, limits the deceleration rate to avoid a crash (DRAC), computed from the current trajectories of $A$ and $R$, to 5\,m/s$^2$, and requires the nominal continuations of the two agents to remain at least 3\,m apart. Together, these terms favor a threat that is created by the maneuver of $A$ rather than by the initial configuration, while limiting its severity:
\begin{equation}
J_{\mathrm{threat}} = \frac{[\,g - 2\,\mathrm{m}\,]_+}{2\,\mathrm{m}} + [\,\mathrm{DRAC} - 5\,\mathrm{m/s^2}\,]_+ + \frac{[\,3\,\mathrm{m} - g_0\,]_+}{3\,\mathrm{m}}.
\end{equation}
Here, $g = \min_t \|x_A(t) - \bar{x}_R(t)\|$ is the minimum gap between $A$ and the nominal continuation of $R$.
$\mathrm{DRAC} = \max_t \dot{d}_t^2 / (2 d_t)$, where $d_t = \|x_A(t) - x_R(t)\|$ is the distance between the two agents and $\dot{d}_t$ their closing speed, set to zero when they move apart; a stop-gradient is applied to $R$ in this part.
$g_0$ is the minimum gap between the nominal continuations of $A$ and $R$.
For \textsc{Sudden brake} and \textsc{Cut-in}, the lane of the nominal continuation of $R$ is the lane $R$ occupies; for \textsc{Crossing}, it is the lane sequence of $R$ selected at placement (Supplementary Sec.~\ref{app:data}), so that the threat is directed at the path $R$ intends to take.

\emph{Maneuver-specific constraints.} $J_{\mathrm{profile}}$ makes the maneuver of $A$ resemble that of real drivers of the interaction type; it has one form per type.

For \textsc{Sudden brake}, $J_{\mathrm{profile}}$ encourages a sustained speed reduction at a target rate of 1.2\,m/s$^2$, with the target speed loss capped at 70\,\% of the initial speed:
\begin{equation}
J_{\mathrm{profile}}^{\text{\textsc{Sudden brake}}} = \operatorname{mean}_{t \ge 1} \frac{[\,n_t - (v_0 - v_t)\,]_+}{n_t}, \qquad n_t = \min(1.2\,t\,\Delta t,\; 0.7\,v_0),
\end{equation}
where $n_t$ is the target speed loss by step $t$; only a smaller speed loss than $n_t$ is penalized.

For \textsc{Cut-in}, $J_{\mathrm{profile}}$ encourages $A$ to follow realistic lateral motion, align its heading with the lane change, and enter the lane of $R$:
\begin{equation}
J_{\mathrm{profile}}^{\text{\textsc{Cut-in}}} = \operatorname{mean}_{t \ge 1} \frac{[\,\ell^{25}_t - \ell_t\,]_+ + [\,\ell_t - \ell^{75}_t\,]_+}{3.5\,\mathrm{m}} + \operatorname{mean}_{t:\,v_t > 1} \frac{2 - c_t}{1 - \cos 0.1} + J_{\mathrm{path}}.
\end{equation}
In the first part, $\ell_t$ is the lateral offset of $A$ from its lane, and $\ell^{25}_t$ and $\ell^{75}_t$ are the first and third quartiles of this offset at step $t$ in real-world cut-ins identified in the nuPlan training logs.
In the second part, $c_t = \cos\angle(\mathbf{h}_t, \mathbf{u}_t) + \cos\angle(\mathbf{v}_t, \mathbf{u}_t)$, where $\mathbf{h}_t$ is the heading, $\mathbf{v}_t = (v_x, v_y)$ the velocity, and $\mathbf{u}_t$ the direction of travel obtained from consecutive positions; it makes the heading turn with the lateral motion.
The third part, $J_{\mathrm{path}}$, moves $A$ onto the lane of $R$ and aligns its heading with that lane:
\begin{equation}
J_{\mathrm{path}} = \sum_{t \ge 1} \Big( \frac{|\lambda_t - \lambda^{*}_t|}{1\,\mathrm{m}} + 1 - \cos\angle(\mathbf{h}_t, \boldsymbol{\tau}_t) \Big)\,\Delta t, \qquad \lambda^{*}_t = \lambda_0\,\big(1 - \sigma(\min(t\,\Delta t / 2\,\mathrm{s},\,1))\big), \qquad \sigma(u) = u^2(3 - 2u).
\end{equation}
Here, $\lambda_t$ is the signed lateral distance of $A$ to the centerline of the lane of $R$, i.e., the lane $R$ occupies at $t_0$ and its successors, and $\boldsymbol{\tau}_t$ is the direction of that centerline at the point nearest to $A$.
The reference $\lambda^{*}_t$ moves from the initial offset $\lambda_0$ of $A$ to the centerline within 2\,s and remains there; deviations to either side of the reference are penalized.

For \textsc{Crossing}, $J_{\mathrm{profile}}$ encourages $A$ to accelerate consistently with real crossing maneuvers and reach the crossing point before $R$:
\begin{align}
J_{\mathrm{profile}}^{\text{\textsc{Crossing}}} &= \operatorname{mean}_{t \ge 1} \frac{[\,\delta^{25}_t - (v_t - v_0)\,]_+ + [\,(v_t - v_0) - \delta^{75}_t\,]_+}{3\,\mathrm{m/s}} + J_{\mathrm{cross}}, \\
J_{\mathrm{cross}} &= \sum_{t \ge 1} \frac{[\,s^{*}_t - s_t\,]_+}{3\,\mathrm{m}}\,\Delta t, \qquad s^{*}_t = s_0 + (s_{\mathrm{cross}} - s_0)\,\min\!\Big(\frac{t\,\Delta t}{t_{\mathrm{cross}} - 0.5\,\mathrm{s}},\,1\Big).
\end{align}
In the first part, $\delta^{25}_t$ and $\delta^{75}_t$ are the first and third quartiles of the speed gained by step $t$ in real-world pull-outs identified in the nuPlan training logs.
In $J_{\mathrm{cross}}$, $s_t$ is the progress of $A$ along its crossing path, i.e., the lane sequence chosen at placement to cross the lane sequence of $R$; $s_{\mathrm{cross}}$ is the arc length at which this path meets the nominal continuation of $R$, and $t_{\mathrm{cross}}$ is the time at which the nominal continuation reaches that point.
The reference $s^{*}_t$ advances at a constant rate and reaches the crossing point 0.5\,s before $R$; $J_{\mathrm{cross}}$ penalizes $A$ only when it falls behind this reference, so that $A$ crosses in front of $R$ rather than behind it.
It has no lateral or heading component.

\textbf{Reactive objective.}
The reactive objective $J_{\mathrm{react}}$ guides $R$ to avoid $A$ through braking or steering: $J_{\mathrm{avoid,R}}$ keeps $R$ away from the generated $A$, and $J_{\mathrm{decel}}$ makes $R$ start decelerating at the onset:
\begin{align}
J_{\mathrm{avoid,R}} &= \operatorname{mean}_t \big( [\,3\,\mathrm{m} - \|x_R(t) - x_A(t)\|\,]_+ + o_{RA}(t) \big), \\
J_{\mathrm{decel}} &= \operatorname{mean}_{t \ge 1} \frac{[\,r\,t\,\Delta t - (v_0 - v_t)\,]_+}{r\,t\,\Delta t}, \qquad r = 1.6 + 0.17\,v_0\ \mathrm{m/s^2},
\end{align}
where $o_{RA}(t)$ is the overlap of the oriented bounding boxes of the two agents, each inflated by 0.5\,m, and $v_0$, $v_t$ are the speeds of $R$.
A stop-gradient is applied to $A$ in both terms, as to $R$ in the adversarial objective, restricting each objective to its respective agent (Sec.~\ref{sec:guidance}); hence $A$ cannot satisfy its terms by moving $R$, and $R$ cannot weaken the threat by moving $A$.
The reactive objective is $J_{\mathrm{react}} = J_{\mathrm{avoid,R}} + J_{\mathrm{decel}}$, with the weights of Table~\ref{tab:term-settings}.

\textbf{Scene guidance.}
Scene guidance keeps every vehicle $i$ being generated apart from the other vehicles, within physical limits, and aligned with its lane:
\begin{align}
J_{\mathrm{avoid}} &= \sum_i \operatorname{mean}_t \big( [\,3\,\mathrm{m} - d_i(t)\,]_+ + o_i(t) \big), \\
J_{\mathrm{phys}} &= \sum_i \operatorname{mean}_t \big( [\,\|a_i(t)\| - 4\,]_+ + [\,|\omega_i(t)| - 1\,]_+ + [\,\|j_i(t)\| - 8\,]_+ + [\,\|x_i(t{+}1) - x_i(t) - \mathbf{v}_i(t)\Delta t\| - 1.5\,]_+ \big), \\
J_{\mathrm{lane}} &= \sum_i \operatorname{mean}_t\, [\,0.3 - \cos\phi_i(t)\,]_+\, e^{-\ell_i(t)/5\,\mathrm{m}},
\end{align}
where $d_i(t)$ is the distance from vehicle $i$ to its nearest neighbor and $o_i(t)$ the overlap of their oriented bounding boxes, each inflated by 0.5\,m.
$a_i$, $\omega_i$, and $j_i$ are the acceleration, yaw rate, and jerk obtained by finite differences, and the fourth part of $J_{\mathrm{phys}}$ ties the velocity $\mathbf{v}_i = (v_x, v_y)$ to the positions.
$\phi_i(t)$ is the angle between the heading and the direction of the nearest lane, and $\ell_i(t)$ is the distance to that lane.
$J_{\mathrm{lane}}$ is nonzero only where $\cos\phi_i(t) < 0.3$, i.e., where the heading differs from the lane direction by more than about 73$^\circ$: it penalizes travel across or against the lane direction, not small deviations from it, and the factor $e^{-\ell_i(t)/5\,\mathrm{m}}$ lowers the penalty for a vehicle far from the nearest lane.
During interaction block generation, $J_{\mathrm{avoid}}$ excludes collisions between $A$ and $R$ to allow close interactions, since their separation is governed by the role-aware objectives; during scene completion, $J_{\mathrm{avoid}}$ between $A$ and $R$ updates only $R$, while all other agent pairs remain constrained.

\textbf{Additional term.}
$J_{\mathrm{map}}$ penalizes, for every vehicle and step, the distance to the nearest map point beyond 2\,m.
It is not used during generation; it is applied, together with scene guidance, only in the regeneration of violating agents (Supplementary Sec.~\ref{app:refine-scene}), where it draws a regenerated vehicle back onto the road.

\begin{table}[H]
\centering
\caption{Settings and weights of the guidance terms.}
\label{tab:term-settings}
\footnotesize
\begin{tabular}{lp{10.5cm}c}
\toprule
Term & Role and setting & Weight \\
\midrule
\multicolumn{3}{l}{\textit{Role-aware guidance: adversarial objective $J_{\mathrm{adv}}$}} \\
$J_{\mathrm{threat}}$ & minimum gap of 2\,m to the nominal continuation of the reactive agent; DRAC of at most 5\,m/s$^2$; nominal continuations of the two agents at least 3\,m apart & 3 \\
$J_{\mathrm{profile}}$, \textsc{Sudden brake} & sustained deceleration of 1.2\,m/s$^2$, with the required speed loss capped at 70\,\% of the initial speed & 3 \\
$J_{\mathrm{profile}}$, \textsc{Cut-in} & three parts & \\
\quad lateral-offset range & lateral offset at each step within the 25--75\,\% range of real-world cut-ins & 10 \\
\quad heading & heading aligned with the direction of travel during the lane change & 3 \\
\quad path to the target lane & lane change into the lane of the reactive agent completed within 2\,s & 10 \\
$J_{\mathrm{profile}}$, \textsc{Crossing} & two parts & \\
\quad speed-gain range & speed gain at each step within the 25--75\,\% range of real-world pull-outs & 10 \\
\quad crossing point & arrival at the crossing point 0.5\,s before the nominal continuation of the reactive agent & 10 \\
\midrule
\multicolumn{3}{l}{\textit{Role-aware guidance: reactive objective $J_{\mathrm{react}}$}} \\
$J_{\mathrm{avoid,R}}$ & separation of at least 3\,m from the adversarial agent, under stop-gradient & 3 \\
$J_{\mathrm{decel}}$ & speed loss of at least $r\,t\,\Delta t$ by step $t$, with $r = 1.6 + 0.17\,v_0$\,m/s$^2$ and $v_0$ the initial speed of the reactive agent & 10 \\
\midrule
\multicolumn{3}{l}{\textit{Scene guidance $J_{\mathrm{scene}}$}} \\
$J_{\mathrm{avoid}}$ & separation of at least 3\,m from the nearest vehicle, with bounding boxes inflated by 0.5\,m, for every vehicle; between $A$ and $R$, off during interaction block generation and moving only $R$ during scene completion & 30 \\
$J_{\mathrm{phys}}$ & acceleration, yaw rate, and jerk within 4\,m/s$^2$, 1\,rad/s, and 8\,m/s$^3$; velocity consistent with the positions & 1 \\
$J_{\mathrm{lane}}$ & heading within about 73$^\circ$ of the direction of the nearest lane, weighted by $e^{-\ell/5\,\mathrm{m}}$ with the distance $\ell$ to that lane & 1 \\
\midrule
\multicolumn{3}{l}{\textit{Additional term (regeneration of violating agents only)}} \\
$J_{\mathrm{map}}$ & distance to the nearest map point at most 2\,m & 1 \\
\bottomrule
\end{tabular}
\end{table}
\clearpage \section{Refinement Procedure}
\label{app:refine}

Each generated state contains position, heading, and velocity as separate components (Sec.~\ref{sec:problem}), and the scene is generated chunk by chunk.
A generated scene can therefore contain motion that no vehicle can drive, for example a velocity that disagrees with the displacement between consecutive positions, and other agents that collide with each other or leave the road.
The refinement reduces these violations in the steps of Sec.~\ref{sec:generation}, summarized in Table~\ref{tab:refine-overview}: the regeneration of violating chunks during scene completion, the regeneration of violating agents at the end of scene completion, the kinematic correction, and a final regeneration of violating agents.
Every step concerns physical and map consistency only: no scenario is selected, discarded, or regenerated according to whether its interaction succeeds, and the generation metrics are computed on the final scenes.
The intermediate refinement stages, i.e., the contribution of each step and whether the kinematic correction changes the generated interaction, are analyzed separately in Supplementary Sec.~\ref{app:ablation-revision}.
Unless stated otherwise, the quantities below are computed from the generated states (position, heading, velocity, size) at the 0.5\,s steps of the scene, with accelerations and yaw rates as finite differences over one step; collisions are checked at 0.1\,s resolution.

\begin{table}[H]
\centering
\caption{Steps of the refinement.}
\label{tab:refine-overview}
\footnotesize
\begin{tabular}{p{2.5cm}p{3.3cm}p{3.0cm}p{3.6cm}p{2.6cm}}
\toprule
Step & Applied to & Trigger & Correction & End \\
\midrule
Regeneration of violating chunks (\ref{app:refine-chunk}) & each agent of every chunk generated outside the interaction interval, right after the chunk & motion discontinuity, physical infeasibility, and road violation, with a summed excess above 0.5 & the violating agents of the chunk are noised again and denoised with 8 denoising calls & no violation, or after two regenerations \\
Kinematic correction (\ref{app:kinematic}) & $A$, $R$, and agents with infeasible motion (Algorithm~\ref{alg:jard}) & for agents other than $A$ and $R$, the infeasibility test of Supplementary Sec.~\ref{app:kinematic} & the trajectory is replaced by the closest trajectory of a vehicle model with bounded controls, keeping the state at $t_0$ & one pass \\
Regeneration of violating agents (\ref{app:refine-scene}) & every agent other than $A$ and $R$ & collision, off-road, comfort, or lane-direction violation & the violating agents are noised again together and denoised with 16 denoising calls, with increasing noise levels & no agent violates, or after 11 rounds \\
\bottomrule
\end{tabular}
\end{table}

\subsection{Regeneration of Violating Chunks}
\label{app:refine-chunk}

\textbf{Applied to.}
Newly generated chunks are checked per agent immediately after each step of the completion order outside the interaction interval (Algorithm~\ref{alg:jard}).
The interaction block and the chunks of the other agents within the same interval are not checked.

\textbf{Check.}
Table~\ref{tab:refine-chunk} lists the three checks.
Each check yields a non-negative excess over its threshold, averaged over the steps of the chunk; an agent violates the checks when the sum $e$ of the three excesses exceeds 0.5.

\textbf{Correction.}
The violating agents of the chunk are noised again to a level that grows linearly with $e$, from 0.1 to 0.6 and saturating at $e=3$, and are denoised with 8 denoising calls and the same guidance as that step of the completion order, while every other agent and chunk stays fixed.
An agent that resumes moving after stopping in the interaction block is noised to at least 0.4, so that the regeneration can change its motion, not only smooth it.

\textbf{End.}
The chunk is checked again after each regeneration; after two regenerations, an agent that still violates them is kept and left to the later steps.
Once the last chunk has been generated, scene completion ends with one pass of the regeneration of violating agents (Supplementary Sec.~\ref{app:refine-scene}).

\begin{table}[H]
\centering
\caption{Checks and regeneration of violating chunks during scene completion.}
\label{tab:refine-chunk}
\footnotesize
\begin{tabular}{p{3.4cm}p{11.6cm}}
\toprule
\multicolumn{2}{l}{\textit{Checks (excess over the threshold, averaged over the chunk)}} \\
Motion discontinuity & position of the chunk's boundary step more than 2\,m, or its velocity more than 3\,m/s, from the adjacent step of the already generated chunk of the same agent \\
Physical infeasibility & acceleration above 4\,m/s$^2$; yaw rate above 1\,rad/s; speed above 40\,m/s; jerk above 8\,m/s$^3$; displacement over a step differing from the velocity times the step by more than 1.5\,m; heading vector off unit length by more than 0.1; length outside 0.3--20\,m or width outside 0.3--3\,m \\
Road violation & position more than 2\,m from the nearest point of every map element \\
Violation & sum $e$ of the three excesses above 0.5 \\
\midrule
\multicolumn{2}{l}{\textit{Regeneration of the violating agents}} \\
Noise level & $0.1 + 0.5\,\min(e/3,\,1)$, in $[0.1, 0.6]$; at least 0.4 for an agent that resumes moving after stopping in the interaction block \\
Denoising & 8 calls, the guidance of the same step of the completion order, only the violating agents of the chunk \texttt{ACTIVE} \\
Repetitions & at most 2, each followed by the checks; an agent that still violates them is kept \\
\bottomrule
\end{tabular}
\end{table}

\subsection{Kinematic Correction}
\label{app:kinematic}

\textbf{Purpose.}
Each generated state contains position, heading, and velocity as separate components (Sec.~\ref{sec:problem}), and nothing in the network ties them together.
A generated trajectory can therefore be inconsistent with any drivable motion, for example a velocity that does not match the displacement between consecutive positions, a heading that does not follow the direction of motion, or a jump in position just before the onset step $t_0$, where the generated motion before $t_0$ has to meet the fixed logged state at $t_0$.
The kinematic correction replaces such a trajectory by the closest trajectory of a vehicle model with bounded controls, so that every corrected trajectory can be driven by a car within the comfort limits of nuPlan.

\textbf{Applied to.}
As in Algorithm~\ref{alg:jard}, the correction is applied to $A$, $R$, and agents with infeasible motion; the physical limits on the motion of $A$ and $R$ enter every interaction metric (Sec.~\ref{sec:setup} and Table~\ref{tab:impl-evaluator}).
Every other vehicle (median length at least 3\,m, observed on at least three timesteps) has infeasible motion, and is corrected, if on any step its longitudinal or lateral acceleration computed from the positions exceeds 8\,m/s$^2$, its yaw rate exceeds 1.5\,rad/s while it moves faster than 1\,m/s, it moves faster than 1\,m/s against its own heading, its velocity differs from the speed implied by its positions by more than 2\,m/s, or its position jumps by more than 1\,m within a step while its velocity is below 0.5\,m/s.
Exceeding the comfort limits alone does not trigger the correction of these vehicles, because real drivers exceed them as well, and correcting such trajectories would remove the natural variation of the other agents.
The correction is a single pass. Afterwards, violating agents other than $A$ and $R$ are regenerated with $A$ and $R$ held fixed (Supplementary Sec.~\ref{app:refine-scene}), since the corrected $A$ and $R$ may now collide with them.

\textbf{Vehicle model.}
We use a unicycle model with state $s=(x,y,\theta,v)$, i.e., position, heading, and speed, and controls $u=(a,\omega)$, i.e., longitudinal acceleration and yaw rate:
\begin{equation}
\dot{x}=v\cos\theta,\quad \dot{y}=v\sin\theta,\quad \dot{\theta}=\omega,\quad \dot{v}=a .
\end{equation}
The controls are held constant over each 0.5\,s step of the scene, and the model is integrated with five substeps of 0.1\,s; the speed is clipped at zero, so the vehicle never moves backward.
The controls are bounded by construction rather than by penalties:
\begin{equation}
a = a_{\min} + (a_{\max}-a_{\min})\,\sigma(p), \qquad \omega = \omega_{\lim}(v)\,\tanh(q),
\end{equation}
where $p$ and $q$ are free parameters per step and $\sigma$ is the logistic function.
The yaw-rate limit depends on the speed,
\begin{equation}
\omega_{\lim}(v)=\min\!\Big(\frac{v\tan\delta_{\max}}{\ell}+\omega_0,\ \frac{a_{\mathrm{lat},\max}}{\max(v,\,0.1\,\mathrm{m/s})},\ \omega_{\max}\Big),
\end{equation}
where the first term is the yaw rate of a kinematic bicycle model~\cite{kong2015kinematic} at the maximum steering angle $\delta_{\max}=35^\circ$ with wheelbase $\ell=2.9$\,m plus a small allowance $\omega_0=0.1$\,rad/s for heading noise, the second term keeps the lateral acceleration $v\omega$ below $a_{\mathrm{lat},\max}$, with the speed floored at 0.1\,m/s so that the limit is defined at standstill, and the third is an absolute limit.
The acceleration and yaw-rate bounds are the comfort limits of the nuPlan benchmark~\cite{caesar2021nuplan}: $a\in[-4.05,\,2.40]$\,m/s$^2$, $a_{\mathrm{lat},\max}=4.89$\,m/s$^2$, and $\omega_{\max}=0.95$\,rad/s.

\textbf{Fitting.}
Let $\hat{s}_0,\ldots,\hat{s}_n$ be the generated states of one agent on consecutive timesteps, and $s_0,\ldots,s_n$ the states obtained by integrating the model from $s_0=\hat{s}_0$ with controls $u_0,\ldots,u_{n-1}$.
The controls minimize the sum of squared residuals
\begin{equation}
\begin{aligned}
\sum_{t=0}^{n} \Big[ & \big(w_{\parallel} e_{\parallel,t}\big)^2 + \big(w_{\perp} e_{\perp,t}\big)^2 + \big(w_{\theta} (\theta_t-\hat{\theta}_t)\big)^2 + \big(w_{v} (v_t-\hat{v}_t)\big)^2 \Big] \\
& + \sum_{t=1}^{n-1} \big(w_{j} (a_t-a_{t-1})\big)^2 + \sum_{t=1}^{n-1} \big(w_{\omega} (\tanh q_t-\tanh q_{t-1})\big)^2 ,
\end{aligned}
\end{equation}
where $e_{\parallel,t}$ and $e_{\perp,t}$ are the position errors along and across the generated heading $\hat{\theta}_t$, and the heading error is wrapped to $(-\pi,\pi]$.
The last two terms penalize changes between consecutive steps of the acceleration (jerk) and of the yaw-rate control, expressed as the fraction $\tanh q_t$ of its limit.
The residual weights are $w_{\parallel}=w_{\perp}=1$, $w_{\theta}=3$, $w_{v}=0.5$, $w_{j}=0.25$, and $w_{\omega}=8$.
The large steering-change weight lets the corrected trajectory follow a lane change of the generated trajectory but not a step-to-step weave.
The problem is solved with a trust-region reflective least-squares solver, initialized with the controls implied by finite differences of the generated speeds and headings, and limited to 400 function evaluations.

\textbf{Keeping the onset state.}
The state at $t_0$ is the real logged state and must not change.
Each trajectory is therefore fitted in two parts that share this state: the part from $t_0$ onward is integrated forward from it, and the part before $t_0$ is integrated backward from it.
Any mismatch between the generated motion before $t_0$ and the onset state is thus absorbed by the positions before $t_0$ instead of appearing as an abrupt deceleration or acceleration right before $t_0$.
For $A$, the controls before $t_0$ are further limited to $|a|\leq 0.9$\,m/s$^2$ and $|\omega|\leq 0.09$\,rad/s, so that the correction cannot create a maneuver of $A$ before the onset.
A trajectory with gaps is corrected over its contiguous observed span that contains $t_0$ (otherwise its longest span, fitted forward from its first state); spans shorter than three timesteps are left unchanged.

\textbf{Size of the correction.}
On the evaluation scenarios (128 per type, three training seeds), 733--1{,}225 trajectories per set of 128 scenes are corrected, i.e., $A$, $R$, and the kinematically infeasible other agents.
The largest position change along a corrected trajectory has a median of 1.0--1.3\,m and a 90th percentile of 2.4--4.2\,m across these sets.
The correction is part of JARD; the baselines are evaluated on their outputs as generated.

\textbf{Effect on the interaction.}
The correction changes the trajectories of $A$ and $R$ and can therefore also change their interaction.
To separate its effect on the physical feasibility of the motion from its effect on the interaction, Supplementary Sec.~\ref{app:ablation-revision} evaluates the same scenarios before and after the correction, with and without the physical limits of the interaction metrics (Tables~\ref{tab:kc-role} and~\ref{tab:kc-transition}).

\subsection{Regeneration of Violating Agents}
\label{app:refine-scene}

\textbf{Applied to.}
Every agent other than $A$ and $R$, after the kinematic correction; $A$ and $R$ keep their corrected trajectories.
The same procedure also ends scene completion (Supplementary Sec.~\ref{app:refine-chunk}), before the kinematic correction.

\textbf{Check.}
Each agent is checked for the four violations of Table~\ref{tab:refine-scene}.
Contacts are tested between oriented boxes at 0.1\,s resolution, as in the evaluation; the other three checks concern vehicles that move faster than 2\,m/s at some step of the scene, so that parked vehicles, whose boxes touch in the real logs as well, are not regenerated for standing where the log put them.
The off-road check tests the centre of a vehicle, whereas the off-road rate of the evaluation tests the corners of its bounding box (Table~\ref{tab:impl-evaluator}); a vehicle can therefore pass this check and still be counted as off-road in the evaluation.

\textbf{Correction.}
All violating agents are regenerated together: their entire trajectories are noised again to the noise level of the round and denoised with 16 denoising calls under scene guidance ($J_{\mathrm{avoid}}$, $J_{\mathrm{phys}}$, $J_{\mathrm{lane}}$) and $J_{\mathrm{map}}$ of Supplementary Sec.~\ref{app:guidance}, each guidance update clipped to a norm of $1.0\,\sigma_\tau$ as in generation (Table~\ref{tab:impl-hparams}).
$J_{\mathrm{map}}$, which is not used during generation, draws a regenerated vehicle back onto the road.
$A$, $R$, and every agent without violations stay fixed; another agent changed by the kinematic correction is regenerated only if it still has a violation.

\textbf{End.}
The rounds use the noise levels 0.1, 0.2, 0.3, 0.4, 0.5, 0.6, 0.8, 1.0, 1.0, 1.0, and 1.0, each starting from the scene left by the previous round.
The procedure stops as soon as no agent has a violation; after the last round, any remaining violations are kept without further correction.

\begin{table}[H]
\centering
\caption{Regeneration of violating agents.}
\label{tab:refine-scene}
\footnotesize
\begin{tabular}{p{3.4cm}p{11.6cm}}
\toprule
\multicolumn{2}{l}{\textit{Violations (agents other than $A$ and $R$)}} \\
Collision & box overlap with any agent at 0.1\,s resolution while one of the two is a moving vehicle (length at least 3\,m, speed above 2\,m/s), or any contact with $A$ or $R$ while either moves faster than 1\,m/s; $A$ and $R$ are never regenerated, so in a collision between two other agents both are violating, and in a collision with $A$ or $R$ only the other agent is \\
Off-road & centre at least 0.3\,m outside the drivable area on a step with speed above 1\,m/s \\
Comfort & longitudinal acceleration above 4.05\,m/s$^2$ or lateral acceleration above 4.89\,m/s$^2$ in magnitude on a step with speed above 2\,m/s (the comfort limits of nuPlan~\cite{caesar2021nuplan}) \\
Lane direction & vehicle of at least 3\,m whose heading differs by more than 100$^\circ$ from the nearest lane centerline within 3\,m on at least three steps with speed above 2\,m/s, with no centerline within 45$^\circ$ of its heading as close (within 1\,m), and no crossing centerline within 6\,m, so that a turn across oncoming lanes does not count \\
\midrule
\multicolumn{2}{l}{\textit{Regeneration of the violating agents}} \\
Noise levels & 0.1, 0.2, 0.3, 0.4, 0.5, 0.6, 0.8, 1.0, 1.0, 1.0, 1.0 (one round each, stopped once no agent has a violation) \\
Denoising & 16 calls per round over the entire trajectory of every violating agent; guidance: $J_{\mathrm{avoid}}$ 30 (3\,m + 0.5\,m margin), $J_{\mathrm{phys}}$ 1, $J_{\mathrm{lane}}$ 1, $J_{\mathrm{map}}$ 1 (Supplementary Sec.~\ref{app:guidance}); guidance update clipped to a norm of $1.0\,\sigma_\tau$ \\
Fixed & $A$, $R$, and every agent without violations \\
Applied & after the kinematic correction, and once at the end of scene completion \\
\bottomrule
\end{tabular}
\end{table}
\clearpage \section{Implementation Details}
\label{app:impl}

This section collects the settings behind the experiments: the backbone and its two training stages, sampling, the evaluation metrics and the CCD models, the adapted baselines, and the closed-loop planner evaluation and fine-tuning.
The guidance terms, the refinement, and the interaction placement have their own sections (Supplementary Sec.~\ref{app:guidance}, \ref{app:refine}, and~\ref{app:data}) and are not repeated here.

\textbf{Backbone, training, and sampling.}
Each nuPlan~\cite{caesar2021nuplan} scene holds up to 128 vehicles over 21 timesteps at 0.5\,s (2\,s of history, 8\,s of future) in chunks of 3 timesteps, with 128 map polylines of 21 points within 100\,m.
The backbone is the Nexus~\cite{zhou2025decoupled} denoiser with its Perceiver map encoder, trained in two stages: Nexus is retrained on the nuPlan training split, and JARD is then trained from it with randomly sampled chunk generation modes (\texttt{FIXED}, \texttt{ACTIVE}, \texttt{MASKED}; Sec.~\ref{sec:problem}) and the loss on the \texttt{ACTIVE} chunks.
At sampling, the states of all agents at $t_0$ remain fixed at their logged values (Sec.~\ref{sec:problem}).
Table~\ref{tab:impl-hparams} lists the training and sampling settings; both training stages and the generation evaluations use three training seeds.

\begin{table}[H]
\centering
\caption{Backbone, training, and sampling.}
\label{tab:impl-hparams}
\footnotesize
\begin{tabular}{p{3.4cm}p{11.6cm}}
\toprule
\multicolumn{2}{l}{\textit{Model}} \\
Denoiser & Diffusion Transformer (DiT), 4 blocks, hidden size 256, 8 state dimensions ($x$, $y$, $\sin\theta$, $\cos\theta$, $v_x$, $v_y$, length, width); $v$-prediction on a shifted-cosine schedule \\
Map encoder & Perceiver, 128 latents of size 256, 2 blocks; lanes, lane connectors, stop lines, and crosswalks \\
\midrule
\multicolumn{2}{l}{\textit{Nexus retraining}} \\
Data, epochs & nuPlan training split (535,071 samples), 153 epochs \\
Optimizer & Adam with decoupled weight decay (AdamW), learning rate $10^{-3}$, weight decay 0.01, 10 warm-up epochs then cosine decay to $10^{-6}$ \\
Batch, precision & $64 \times 16$ accumulation steps (1,024); bfloat16; gradient clipping 1.0 \\
\midrule
\multicolumn{2}{l}{\textit{JARD training}} \\
Initialization, epochs & the retrained Nexus; 12 epochs, the checkpoint after the last epoch \\
Optimizer & AdamW, learning rate $3\times10^{-4}$, weight decay 0.01, 1 warm-up epoch then cosine decay to $10^{-6}$ \\
Batch, precision & $128 \times 8$ accumulation steps (1,024); bfloat16; gradient clipping 1.0 \\
Chunk modes in training & \texttt{ACTIVE} chunks: with probability 0.7 a block of 2 / 3 / 4 close, converging agents (0.55 / 0.30 / 0.15), otherwise a block of 1--4 randomly chosen agents (0.1 / 0.6 / 0.2 / 0.1), over 1 / 2 / 3 chunks (0.2 / 0.4 / 0.4); the first state of the adversarial agent given with probability 0.7, the first timestep of the other agents with probability 0.5 \\
\midrule
\multicolumn{2}{l}{\textit{Sampling}} \\
Denoising calls & 32 for interaction block generation and 16 for each of the six scene completion stages, i.e., 128 base calls (Sec.~\ref{sec:setup}), and 8 for a regenerated chunk, which gives the 208 calls on average with the regeneration of violating chunks (Sec.~\ref{sec:setup}); noise levels $\sigma_k=(1-k/K)^3$, $k=0,\ldots,K$, for $K$ calls \\
Guidance step & gradient computed on the predicted clean sample; the update of each chunk of each agent clipped to a norm of $1.0\,\sigma_\tau$, where $\sigma_\tau$ is the noise level of the current denoising step \\
States at $t_0$ & noise level 0.001, held fixed; $A$ and $R$ kept present for 4.5\,s from $t_0$ \\
Initial noise level of a chunk & the smaller of a temporal and a spatial level, linear in the distance to the already generated chunks (3 chunks, 10\,m), in $[0.05, 1]$ \\
\bottomrule
\end{tabular}
\end{table}

\textbf{Evaluation metrics.}
\emph{Conflict} and \emph{Evaded} use the nominal continuation of Sec.~\ref{sec:setup}: the lane an agent followed over the last 1\,s before the onset, continued at its speed at $t_0$ for 3\,s.
Table~\ref{tab:impl-evaluator} lists the rules; contacts are always tested between oriented boxes at 0.1\,s resolution, and motion realism is measured against the real log of the same scene.
Except for the analysis of the refinement stages in Supplementary Sec.~\ref{app:ablation-revision}, every metric is computed on the final scenes, and the interaction metrics are percentages of all scenarios of a set.
Table~\ref{tab:metric-split} shows how the interaction metrics relate: a conflict is either evaded, or ends in a collision of $R$ with $A$ that is preventable or unpreventable, or is another conflict, in which $R$ avoids $A$ but goes off-road, travels against its lane direction, collides with another agent, or violates the physical limits (Sec.~\ref{sec:setup}).
\emph{Conflict} is therefore the sum of these four columns; the last column gives the collisions of $A$ with $R$ that are not part of a conflict because they fail the validity conditions.

\begin{table}[H]
\centering
\caption{Evaluation metrics.}
\label{tab:impl-evaluator}
\footnotesize
\begin{tabular}{p{3.4cm}p{11.6cm}}
\toprule
Nominal continuation & lane followed over the last 1\,s before $t_0$, speed at $t_0$, for 3\,s (6 steps) \\
Physical limits & from $t_0$ on: deceleration at most 0.774\,g~\cite{unece2021r157}, acceleration magnitude at most 11.5\,m/s$^2$~\cite{althoff2017commonroad}, from positions at 0.5\,s \\
Threat & the nominal continuation of $R$ collides with the generated trajectory of $A$ within 3\,s (time to collision below 3\,s), despite collision-free nominal continuations; $A$ deviates from its nominal continuation at some step \\
Conflict & (1) the nominal continuation of $R$ collides with the generated trajectory of $A$ within 3\,s, despite collision-free nominal continuations, with $A$ remaining on-road, following its lane direction, and avoiding other agents; or (2) the generated trajectories of $A$ and $R$ collide, without these additional requirements. In either case, a conflict is valid only if $A$ remains on-road, avoids collisions with agents other than $R$, and satisfies the physical limits \\
Invalid & conflicts that fail the validity conditions, distinct from valid \emph{Conflict} cases; reported in parentheses after \emph{Conflict} \\
Evaded & a conflict in which the generated trajectory of $R$ avoids collisions with all agents while remaining on-road, following its lane direction, and satisfying the physical limits in \emph{Conflict} \\
Preventable & a conflict in which the generated trajectory of $R$ collides with $A$, but at least one CCD model of Table~\ref{tab:impl-ccd} avoids the collision \\
Unpreventable & a conflict in which the generated trajectory of $R$ collides with $A$ and none of the three CCD models avoids the collision \\
On the road & no corner of the bounding box 0.3\,m or more outside the drivable area on a step at which the vehicle moves faster than 1\,m/s (the drivable-area rule of nuPlan~\cite{caesar2021nuplan}, applied to moving vehicles) \\
Scene quality & vehicles of at least 3\,m present for at least 3 steps; collision: box overlap at any step, in \% of vehicles; off-road: not on the road by the rule above, in \% of vehicles; realism: $W_1$ distance between the per-vehicle $|a_{\mathrm{lon}}|$ and jerk distributions of the generated and the real moving vehicles of the same scenes \\
\bottomrule
\end{tabular}
\end{table}

\begin{table}[H]
\centering
\caption{Conflicts split by the outcome of the generated $R$ (\% of scenarios, mean$\pm$std over three seeds).}
\label{tab:metric-split}
\footnotesize
\setlength{\tabcolsep}{4pt}
\begin{tabular}{lcccccc}
\toprule
& & \multicolumn{4}{c}{Outcome of $R$ in the conflict} & $A$--$R$ collision \\
\cmidrule(lr){3-6}
Method & Conflict & Evaded & Preventable & Unpreventable & Other & outside conflicts \\
\midrule
Nexus-CAT & 16.4$\pm$1.5 & \phantom{0}1.8$\pm$0.9 & \phantom{0}9.9$\pm$1.1 & \phantom{0}2.6$\pm$1.5 & 2.1$\pm$0.2 & \phantom{0}4.7$\pm$0.2 \\
CTG++ & 98.4$\pm$0.4 & \phantom{0}0.0$\pm$0.0 & 53.3$\pm$3.7 & 45.1$\pm$3.4 & 0.0$\pm$0.0 & \phantom{0}1.1$\pm$0.5 \\
CCFM & 28.0$\pm$0.7 & \phantom{0}4.7$\pm$0.6 & \phantom{0}9.6$\pm$0.6 & \phantom{0}9.9$\pm$1.3 & 3.7$\pm$0.7 & 16.7$\pm$1.5 \\
JARD & 63.9$\pm$2.8 & 49.6$\pm$1.5 & \phantom{0}2.0$\pm$0.4 & \phantom{0}7.3$\pm$1.3 & 5.0$\pm$0.6 & \phantom{0}0.0$\pm$0.0 \\
\bottomrule
\end{tabular}
\end{table}

\textbf{CCD models.}
\emph{Preventable} and \emph{Unpreventable} replace $R$ with a careful and competent driver (CCD) model in the conflicts in which the generated $R$ collides with $A$, following the responsibility attribution of~\cite{xiao2026learning}.
The model follows the generated path of $R$ at the generated speed of $R$ until it triggers, then brakes with its own rule while the generated $A$ and every other agent replay the scenario; the replay runs at 0.1\,s, and the collision is prevented if the braking model's box never overlaps $A$'s.
Table~\ref{tab:impl-ccd} gives the three models and their parameters, which follow the regulation texts and~\cite{xiao2026learning}.

\begin{table}[H]
\centering
\caption{CCD models of Preventable and Unpreventable.}
\label{tab:impl-ccd}
\footnotesize
\begin{tabular}{p{3.4cm}p{11.6cm}}
\toprule
Common & reaction time 0.75\,s; brake build-up with a jerk of 12.65\,m/s$^3$; maximum braking 0.774\,g (7.59\,m/s$^2$); the model follows the generated path of $R$, $A$ and the other agents replay the scenario \\
\midrule
FSM~\cite{mattas2020fuzzy,unece2021r157} & Fuzzy Safety Model: the proactive and the critical fuzzy surrogate from the longitudinal gap, the two speeds, and $A$'s deceleration; comfortable braking 4.0\,m/s$^2$, maximum braking 6.0\,m/s$^2$, assumed braking of $A$ 7.0\,m/s$^2$, standstill margin 2.0\,m; braking target between the comfortable and the maximum value by the critical surrogate, capped at 6.0\,m/s$^2$; a laterally offset $A$ counts once its lateral closing reaches the lane before the longitudinal gap closes \\
CC-JP~\cite{jama2020framework} & Japanese careful and competent driver: triggers when the lateral gap of the boxes is below 1.2\,m and the time-to-collision below 2.0\,s; releases the accelerator at 0.4\,m/s$^2$ during the reaction time, then brakes up to 0.774\,g \\
RSS~\cite{shalev2017formal} & Responsibility-Sensitive Safety: triggers when the gap is below the longitudinal safe distance (own acceleration 3.0\,m/s$^2$ during the reaction time, own minimum braking 6.0\,m/s$^2$, $A$'s maximum braking 6.0\,m/s$^2$) and the lateral gap below the lateral safe distance ($A$'s lateral acceleration 1.0\,m/s$^2$, fluctuation margin 0.3\,m); then brakes up to 0.774\,g \\
\bottomrule
\end{tabular}
\end{table}

\textbf{Adapted baselines.}
The three baselines are run on the same 384 scenarios, the same pair $(A, R)$, and the same onset $t_0$ as JARD, with their released code and with weights trained on the nuPlan training split (Table~\ref{tab:impl-baselines}).
Each receives the scenario's real states before $t_0$ as history and the placed states of the pair at $t_0$; what it generates from $t_0$ on is scored exactly as JARD's output, without our refinement.

\begin{table}[H]
\centering
\caption{Adapted baselines.}
\label{tab:impl-baselines}
\footnotesize
\begin{tabular}{p{3.4cm}p{11.6cm}}
\toprule
Nexus-CAT~\cite{zhou2025decoupled,zhang2023cat} & the retrained Nexus of the same seed observes the first 2\,s of the scene and the states of $A$ and $R$ at $t_0$, and generates 32 samples of $A$; CAT's rule keeps the sample whose box touches $R$'s nominal continuation earliest, or, if none touches, the one that comes closest; Nexus then regenerates $R$ and every other agent around the chosen $A$ from the first 2\,s of the scene \\
CTG++~\cite{zhong2023language} & scene diffusion retrained on nuPlan at 0.5\,s (three seeds; history 3\,s, planning horizon 5\,s with replanning); $R$ as the ego vehicle and up to 60 agents within 50\,m of it; $A$ and $R$ keep their logged 3\,s history before $t_0$; guidance at every denoising step: collision guidance between $A$ and $R$ with the paper's collision loss (target $A$, reference $R$, radius 1\,m, symmetric as released), and safety guidance to the other agents with the agent-collision loss over all other pairs and the map loss; 5 samples per step, the best kept \\
CCFM~\cite{li2026ccfm} & flow matching retrained on nuPlan at 0.5\,s (three seeds, 80,000 steps; history 2\,s, horizon 4\,s, replanning every step with one flow integration step and 20 samples, as released); $R$ as the ego vehicle, driven by CCFM's own lane-graph planner, as in its released setting; $A$ the constrained adversary with the collision type of the interaction (rear-end for \textsc{Sudden brake}, cut-in for \textsc{Cut-in}, side for \textsc{Crossing}); every other agent by the flow model \\
\bottomrule
\end{tabular}
\end{table}

\textbf{Closed-loop planner evaluation and fine-tuning.}
In closed-loop evaluation, the planner replaces $R$ at 2\,s, with the scenario's first 2\,s as its history, and drives the remaining 8\,s while every other vehicle replays the scenario, so that a failure can be attributed to the planner's own response.
As post-collision responses are not modeled, only the first collision of the planner's vehicle in a scenario is counted, if it satisfies nuPlan's at-fault criteria~\cite{caesar2021nuplan}; it is classified by its counterpart, i.e., a physically feasible $A$, a physically infeasible $A$, or another agent.
For the evaluation under a matched interaction onset in Sec.~\ref{sec:exp_planner}, the planners are additionally restarted at $t_0$ in the JARD scenarios in which the generated $R$ is \emph{Evaded}: the planner replaces $R$ at $t_0$ instead of at 2\,s, starting from the onset state of the generated $R$ with the scenario before $t_0$ as its history, while every other vehicle replays the scenario; DP matches the onset position exactly, whereas IDM follows a lane-center initialization.
The at-fault collision is counted and classified as above, which gives the rates of 32.4\,\% for IDM and 32.9\,\% for DP with a physically feasible $A$ reported in Sec.~\ref{sec:exp_planner}.
Fine-tuning follows the released recipe of the Diffusion Planner from its released weights, with real-world scenarios taken from training logs only.
Table~\ref{tab:impl-planner} lists both.

\begin{table}[H]
\centering
\caption{Closed-loop planner evaluation and fine-tuning.}
\label{tab:impl-planner}
\footnotesize
\begin{tabular}{p{3.4cm}p{11.6cm}}
\toprule
\multicolumn{2}{l}{\textit{Closed-loop evaluation}} \\
Simulation & the planner replaces $R$ at 2\,s (step 4) with the scenario's first 2\,s as history; 8\,s at 0.1\,s; the other vehicles replay the scenario \\
IDM~\cite{treiber2000congested} & $a = 1.5$\,m/s$^2$, $b = 3.0$\,m/s$^2$, $s_0 = 2$\,m, $T = 1.5$\,s, $\delta = 4$; desired speed the agent's own maximum speed in the scenario; leader the nearest vehicle whose box reaches into the lane corridor within 80\,m, crossing traffic included \\
Diffusion Planner~\cite{zheng2025diffusionplanner} & released checkpoint (32 agents, 2\,s of history, 8\,s plans), replanning every 0.5\,s; tracking within 4\,m/s$^2$ of acceleration, 9\,m/s$^2$ of braking, and 1\,rad/s of yaw rate \\
Collision & the bounding box of the planner's vehicle overlaps that of another agent; agents that already overlap it at 2\,s are ignored; only the first collision of a scenario is counted, if it satisfies nuPlan's at-fault criteria~\cite{caesar2021nuplan} \\
Physically feasible $A$ & the physical limits of Table~\ref{tab:impl-evaluator} from the onset, and no corner of $A$'s bounding box 0.3\,m or more outside the drivable area~\cite{caesar2021nuplan} at any 0.1\,s step from 2\,s on, i.e., while the planner drives; unlike the on-road rule of Table~\ref{tab:impl-evaluator}, the check is not restricted to steps at which $A$ moves faster than 1\,m/s \\
Scenarios & the 384 evaluation scenarios (128 per type) of every method \\
\midrule
\multicolumn{2}{l}{\textit{Fine-tuning}} \\
Optimization & AdamW, learning rate $5\times10^{-4}$, linear warm-up from $0.1\times$ over the first 4 epochs then constant; batch 2,048 (32 micro-batches of 64); 50 epochs of 10 optimizer steps; state perturbation with probability 0.5; drop path 0.1; gradient clipping 5; exponential moving average (EMA) of the weights with decay 0.999, which is evaluated \\
Real data & 20,000 real-world scenarios of the ego vehicle from training logs; the logs of every evaluation set excluded \\
JARD data & one pool of 1,500 scenarios generated on training scenes with the JARD models of the three seeds and shared by the three fine-tuning seeds, 500 per interaction type; the \textsc{Crossing} scenarios comprise 300 in which $R$ drives straight, 50 in which $R$ turns by at least 30$^\circ$, and 150 placed on a turning lane sequence of $R$ (Supplementary Sec.~\ref{app:data}) in which $R$ does not complete the turn; each scenario gives one training sample with the reactive agent as the ego vehicle, the first 2\,s of the scenario as history and the remaining 8\,s as the future, whatever the onset, as in closed-loop evaluation; the sets of 500, 1,000, and 1,500 scenarios are nested and balanced over the types \\
Real-data controls & 500, 1,000, and 1,500 further real-world scenarios from training logs in place of the JARD scenarios; nested, a different set for each seed, disjoint from the 20,000 scenarios \\
Evaluation & closed-loop evaluation as above on 512 held-out real-world safety-critical scenarios (297 \textsc{Sudden brake}, 157 \textsc{Cut-in}, 58 \textsc{Crossing}, typed by the measured relation of $A$ and $R$ at $t_0$) and on 512 nominal scenarios; collision: all collisions of the planner's vehicle, regardless of fault, unlike planner stress testing; off-road: a corner of its bounding box 0.3\,m or more outside the drivable area at any step~\cite{caesar2021nuplan}; three seeds per setting \\
\bottomrule
\end{tabular}
\end{table}
\clearpage \section{Additional Generation Results}
\label{app:results}

This section reports the generation results in more detail: per interaction type (Supplementary Sec.~\ref{app:results-types}), under each CCD model (Supplementary Sec.~\ref{app:results-ccd}), with the conditions of Table~\ref{tab:order} and guidance terms removed, per interaction type (Supplementary Sec.~\ref{app:ablation}), and after each stage of the refinement (Supplementary Sec.~\ref{app:ablation-revision}).
The tables use the 128 evaluation scenarios of each interaction type and the three training seeds, and give the mean and standard deviation over the seeds; the metrics are those of Table~\ref{tab:generation}, defined in Table~\ref{tab:impl-evaluator}.

\subsection{Generation Results per Interaction Type}
\label{app:results-types}

Table~\ref{tab:generation-types} splits Table~\ref{tab:generation} by interaction type.
JARD has the highest \emph{Evaded} rate in every type, 62.0\,\% for \textsc{Sudden brake}, 41.4\,\% for \textsc{Cut-in}, and 45.3\,\% for \textsc{Crossing}, against at most 11.5\,\% for the baselines.
CTG++ forms a conflict in almost every scenario of every type (97.7--99.2\,\%), but none of these conflicts is evaded: in \textsc{Sudden brake}, 87.8\,\% of the scenarios end in a preventable collision, and in \textsc{Cut-in} and \textsc{Crossing}, 66.9 and 58.6\,\% end in an unpreventable one.
CCFM's invalid conflicts outnumber its valid ones in \textsc{Sudden brake} and \textsc{Cut-in} (52.6\,\% of the scenarios in each, against 33.3 and 24.7\,\%), and so do those of Nexus-CAT in \textsc{Cut-in} (11.2 against 6.5\,\%).
JARD's unpreventable collisions are concentrated in \textsc{Cut-in} (13.0\,\%, against 3.9 and 4.9\,\% in the other two types).
In scene quality, JARD has the lowest vehicle collision rate in every type (3.05--3.74\,\%, against at least 11.60\,\% for the baselines and 2.00--3.18\,\% in the real logs), while its off-road rate (5.22--6.09\,\%) is above those of CTG++ and CCFM in every type.

\begin{table}[H]
\centering
\caption{Generation results per interaction type (128 scenarios per type; mean$\pm$std over three seeds; columns as in Table~\ref{tab:generation}; parentheses after Conflict report Invalid).}
\label{tab:generation-types}
\footnotesize
\setlength{\tabcolsep}{3pt}
\begin{tabular}{lcccccccc}
\toprule
& \multicolumn{4}{c}{Interaction quality} & \multicolumn{4}{c}{Scene quality} \\
\cmidrule(lr){2-5}\cmidrule(lr){6-9}
Method & Conflict$\uparrow$ (Invalid) & Evaded$\uparrow$ & Preventable$\downarrow$ & Unpreventable$\downarrow$ & Collision$\downarrow$ & Off-road$\downarrow$ & $W_1|a_{\mathrm{lon}}|\downarrow$ & $W_1$ Jerk$\downarrow$ \\
\midrule
\multicolumn{9}{l}{\textsc{Sudden brake}} \\
Real-world logs & 13.3 (1.6) & 12.5 & 0.0 & 0.0 & 2.22 & 1.07 & -- & -- \\
Nexus-CAT & 20.1$\pm$1.3 (10.7) & \phantom{0}2.3$\pm$1.1 & 15.9$\pm$0.4 & \textbf{0.0$\pm$0.0} & 14.76$\pm$0.42 & 4.41$\pm$0.30 & 1.14$\pm$0.04 & 4.42$\pm$0.18 \\
CTG++ & \textbf{97.7$\pm$1.3} (\phantom{0}2.3) & \phantom{0}0.0$\pm$0.0 & 87.8$\pm$4.2 & 9.9$\pm$2.9 & 12.36$\pm$0.56 & \textbf{2.53$\pm$0.32} & 0.08$\pm$0.01 & 0.18$\pm$0.02 \\
CCFM & 33.3$\pm$2.2 (52.6) & 11.5$\pm$2.4 & 12.2$\pm$1.0 & 0.5$\pm$0.7 & 15.86$\pm$1.36 & 4.03$\pm$0.70 & 0.06$\pm$0.01 & \textbf{0.12$\pm$0.02} \\
JARD & 71.6$\pm$0.4 (\phantom{0}1.8) & \textbf{62.0$\pm$0.7} & \phantom{0}\textbf{0.8$\pm$0.6} & 3.9$\pm$0.6 & \phantom{0}\textbf{3.05$\pm$0.33} & 5.35$\pm$0.24 & \textbf{0.05$\pm$0.02} & 0.17$\pm$0.03 \\
\midrule
\multicolumn{9}{l}{\textsc{Cut-in}} \\
Real-world logs & 0.0 (0.0) & 0.0 & 0.0 & 0.0 & 2.00 & 0.75 & -- & -- \\
Nexus-CAT & \phantom{0}6.5$\pm$1.9 (11.2) & \phantom{0}1.3$\pm$0.4 & \phantom{0}\textbf{1.0$\pm$0.4} & \phantom{0}\textbf{1.8$\pm$0.7} & 11.60$\pm$0.30 & 3.45$\pm$0.19 & 1.18$\pm$0.03 & 4.59$\pm$0.17 \\
CTG++ & \textbf{99.2$\pm$1.1} (\phantom{0}0.3) & \phantom{0}0.0$\pm$0.0 & 32.3$\pm$1.9 & 66.9$\pm$1.0 & 13.48$\pm$0.73 & \textbf{3.14$\pm$0.36} & 0.09$\pm$0.01 & 0.28$\pm$0.02 \\
CCFM & 24.7$\pm$1.3 (52.6) & \phantom{0}1.0$\pm$0.4 & \phantom{0}8.9$\pm$1.9 & 14.8$\pm$2.2 & 17.13$\pm$0.72 & 4.07$\pm$0.54 & 0.08$\pm$0.02 & 0.22$\pm$0.02 \\
JARD & 61.7$\pm$7.7 (\phantom{0}3.4) & \textbf{41.4$\pm$4.0} & \phantom{0}2.6$\pm$0.4 & 13.0$\pm$2.4 & \phantom{0}\textbf{3.50$\pm$0.34} & 5.22$\pm$0.43 & \textbf{0.05$\pm$0.02} & \textbf{0.16$\pm$0.01} \\
\midrule
\multicolumn{9}{l}{\textsc{Crossing}} \\
Real-world logs & 7.0 (0.8) & 7.0 & 0.0 & 0.0 & 3.18 & 1.52 & -- & -- \\
Nexus-CAT & 22.7$\pm$1.9 (\phantom{0}2.3) & \phantom{0}1.8$\pm$1.3 & 12.8$\pm$2.9 & \phantom{0}6.0$\pm$4.1 & 15.97$\pm$0.16 & 9.41$\pm$0.96 & 0.74$\pm$0.01 & 2.90$\pm$0.07 \\
CTG++ & \textbf{98.4$\pm$0.6} (\phantom{0}1.3) & \phantom{0}0.0$\pm$0.0 & 39.8$\pm$6.5 & 58.6$\pm$6.7 & 17.75$\pm$0.64 & 5.96$\pm$0.57 & \textbf{0.06$\pm$0.01} & 0.13$\pm$0.02 \\
CCFM & 25.8$\pm$1.3 (15.4) & \phantom{0}1.6$\pm$1.1 & \phantom{0}7.8$\pm$1.3 & 14.3$\pm$1.3 & 17.10$\pm$1.20 & \textbf{5.88$\pm$0.56} & 0.08$\pm$0.03 & 0.16$\pm$0.03 \\
JARD & 58.3$\pm$2.4 (\phantom{0}4.7) & \textbf{45.3$\pm$3.6} & \phantom{0}\textbf{2.6$\pm$1.0} & \phantom{0}\textbf{4.9$\pm$1.6} & \phantom{0}\textbf{3.74$\pm$0.19} & 6.09$\pm$0.09 & \textbf{0.06$\pm$0.01} & \textbf{0.10$\pm$0.03} \\
\bottomrule
\end{tabular}
\end{table}

\subsection{Preventable and Unpreventable under Each CCD Model}
\label{app:results-ccd}

Table~\ref{tab:generation} counts a collision of the generated $R$ with $A$ in a conflict as preventable when at least one of the three CCD models of Table~\ref{tab:impl-ccd} avoids it, and as unpreventable when none does.
Table~\ref{tab:refdrivers} gives the two rates under each model alone, beside the rates under the three together.
The models differ in when they start to brake, so the rates move by a few points between them, most for CTG++, whose preventable rate is 25.1--41.5\,\% under a single model and 53.3\,\% under the three together.
The order of the methods is the same under every model, and JARD's preventable rate is at most 2.0\,\%.

\begin{table}[tbp]
\centering
\caption{Preventable and Unpreventable under each CCD model alone and under the three together, as in Table~\ref{tab:generation} (\% of scenarios, mean$\pm$std over three seeds).}
\label{tab:refdrivers}
\footnotesize
\setlength{\tabcolsep}{3.5pt}
\begin{tabular}{lcccccccc}
\toprule
& \multicolumn{4}{c}{Preventable$\downarrow$} & \multicolumn{4}{c}{Unpreventable$\downarrow$} \\
\cmidrule(lr){2-5}\cmidrule(lr){6-9}
Method & FSM & CC-JP & RSS & Any of three & FSM & CC-JP & RSS & None of three \\
\midrule
Nexus-CAT & \phantom{0}8.6$\pm$0.9 & \phantom{0}7.5$\pm$0.4 & \phantom{0}8.8$\pm$1.0 & \phantom{0}9.9$\pm$1.1 & \phantom{0}3.9$\pm$1.1 & \phantom{0}5.0$\pm$0.7 & \phantom{0}3.7$\pm$1.1 & \phantom{0}2.6$\pm$1.5 \\
CTG++ & 34.8$\pm$2.5 & 25.1$\pm$5.4 & 41.5$\pm$4.0 & 53.3$\pm$3.7 & 63.6$\pm$2.2 & 73.4$\pm$5.1 & 56.9$\pm$3.7 & 45.1$\pm$3.4 \\
CCFM & \phantom{0}6.3$\pm$0.8 & \phantom{0}5.9$\pm$0.3 & \phantom{0}7.8$\pm$0.4 & \phantom{0}9.6$\pm$0.6 & 13.2$\pm$1.2 & 13.6$\pm$0.8 & 11.7$\pm$0.9 & \phantom{0}9.9$\pm$1.3 \\
JARD & \phantom{0}1.3$\pm$0.4 & \phantom{0}1.6$\pm$0.7 & \phantom{0}1.6$\pm$0.2 & \phantom{0}2.0$\pm$0.4 & \phantom{0}8.0$\pm$1.2 & \phantom{0}7.6$\pm$1.4 & \phantom{0}7.7$\pm$1.2 & \phantom{0}7.3$\pm$1.3 \\
\bottomrule
\end{tabular}
\end{table}

\subsection{Ablations per Interaction Type}
\label{app:ablation}

Tables~\ref{tab:abl-types-brk}, \ref{tab:abl-types-lat}, and~\ref{tab:abl-types-x} repeat the conditions of Table~\ref{tab:order} for each interaction type and remove individual guidance terms of Table~\ref{tab:term-settings}, or the stated groups of terms.
Every row is generated like JARD except for the stated change; as in Table~\ref{tab:order}, the One-shot and $L=21$ rows use JARD's base budget of 128 denoising calls (One-shot: one pass of 128 calls over the whole scene; $L=21$: 85 calls for the pair and 43 for the other agents).

\textbf{Adversarial objective.}
Without $J_{\mathrm{adv}}$, a conflict remains in 23.7\,\% of the \textsc{Sudden brake} scenarios, 3.4\,\% of the \textsc{Cut-in} scenarios, and 12.5\,\% of the \textsc{Crossing} scenarios, against 71.6, 61.7, and 58.3\,\% for JARD.
In \textsc{Sudden brake}, both of its terms are needed (46.4\,\% without $J_{\mathrm{threat}}$, 39.8\,\% without $J_{\mathrm{profile}}$).
In \textsc{Cut-in} and \textsc{Crossing}, one term or one part of $J_{\mathrm{profile}}$ can be removed and most conflicts remain (58.6--61.2\,\% in \textsc{Cut-in}, 50.5--54.9\,\% in \textsc{Crossing}); removing both parts of $J_{\mathrm{profile}}$ in \textsc{Crossing} leaves 20.6\,\%.

\textbf{Reactive objective.}
Without $J_{\mathrm{react}}$, the collisions between $A$ and $R$ rise from 4.7 to 24.7\,\% in \textsc{Sudden brake}, from 15.6 to 24.2\,\% in \textsc{Cut-in}, and from 7.6 to 40.6\,\% in \textsc{Crossing}, and \emph{Evaded} falls to 46.1, 20.8, and 15.4\,\%.
In \textsc{Sudden brake} and \textsc{Crossing}, the loss comes from $J_{\mathrm{decel}}$: without it the $A$--$R$ collisions are 21.4 and 37.0\,\%, against 4.7 and 8.9\,\% without $J_{\mathrm{avoid,R}}$.
In \textsc{Cut-in}, both terms contribute (\emph{Evaded} 34.6\,\% without $J_{\mathrm{avoid,R}}$ and 32.6\,\% without $J_{\mathrm{decel}}$).

\textbf{Scene guidance.}
Removing a scene term leaves \emph{Evaded} within 60.2--60.7\,\% in \textsc{Sudden brake}, 39.1--46.1\,\% in \textsc{Cut-in}, and 44.8--46.4\,\% in \textsc{Crossing}.
$J_{\mathrm{avoid}}$ is the term that holds the vehicle collision rate, which is 7.05, 8.11, and 7.23\,\% without it, against 3.05, 3.50, and 3.74\,\% for JARD.

\textbf{Conditions of Table~\ref{tab:order}.}
The onset matters most in \textsc{Crossing}, where the same pair with a random onset forms a conflict in 24.2\,\% of the scenarios, and least in \textsc{Cut-in} (59.4\,\%).
$L=1$ reaches \emph{Evaded} rates of 39.1, 28.6, and 48.7\,\%, but with vehicle collision rates of 7.63--9.16\,\% and off-road rates of 9.33--13.45\,\%, against 3.05--3.74 and 5.22--6.09\,\% for JARD.
Sequential and One-shot are furthest from JARD in \textsc{Crossing} (\emph{Evaded} 15.9 and 29.2\,\%, against 45.3\,\%).

\textbf{Significance tests.}
The scenario-level paired tests of Sec.~\ref{sec:ablation} between JARD and the Sequential and One-shot conditions use the 384 evaluation scenarios, pooled over the three types, and the same three trained models, so that only the generation strategy differs.
For each scenario, we count the seeds, from 0 to 3, in which it is a \emph{Conflict} (or \emph{Evaded}) under JARD and under the compared condition, take the difference, and apply the exact two-sided sign-flip test over the scenarios, as for the fine-tuning results (Supplementary Sec.~\ref{app:finetune-tests}).

\begin{table}[tbp]
\centering
\caption{Conditions of Table~\ref{tab:order} and removed guidance terms: \textsc{Sudden brake} (128 scenarios; \%, mean$\pm$std over three seeds).}
\label{tab:abl-types-brk}
\footnotesize
\setlength{\tabcolsep}{4pt}
\begin{tabular}{lccccc}
\toprule
& \multicolumn{3}{c}{Interaction quality} & \multicolumn{2}{c}{Scene quality} \\
\cmidrule(lr){2-4}\cmidrule(lr){5-6}
Condition & Conflict$\uparrow$ & $A$--$R$ collision$\downarrow$ & Evaded$\uparrow$ & Collision$\downarrow$ & Off-road$\downarrow$ \\
\midrule
\multicolumn{6}{l}{\textit{Adversarial agent $A$, Reactive agent $R$, Onset $t_0$}} \\
Random $A$--$R$, random onset & \phantom{0}6.2{\scriptsize$\pm$0.6} & \phantom{0}1.8{\scriptsize$\pm$0.4} & \phantom{0}4.2{\scriptsize$\pm$0.4} & 2.65{\scriptsize$\pm$0.28} & 5.29{\scriptsize$\pm$0.24} \\
Random $A$--$R$, nearby onset & \phantom{0}4.9{\scriptsize$\pm$1.0} & \phantom{0}0.3{\scriptsize$\pm$0.4} & \phantom{0}4.7{\scriptsize$\pm$0.6} & 2.75{\scriptsize$\pm$0.29} & 5.59{\scriptsize$\pm$0.27} \\
Same $A$--$R$, random onset & 53.1{\scriptsize$\pm$4.2} & \phantom{0}4.2{\scriptsize$\pm$0.7} & 45.6{\scriptsize$\pm$4.5} & 3.19{\scriptsize$\pm$0.55} & 5.18{\scriptsize$\pm$0.49} \\
\midrule
\multicolumn{6}{l}{\textit{Temporal chunk length $L$}} \\
$L=1$ & 58.1{\scriptsize$\pm$3.1} & 12.8{\scriptsize$\pm$0.4} & 39.1{\scriptsize$\pm$4.2} & 7.63{\scriptsize$\pm$0.82} & 9.33{\scriptsize$\pm$0.57} \\
$L=21$ & 52.6{\scriptsize$\pm$0.4} & 45.1{\scriptsize$\pm$2.7} & \phantom{0}6.8{\scriptsize$\pm$3.0} & 5.08{\scriptsize$\pm$0.71} & 6.62{\scriptsize$\pm$0.59} \\
\midrule
\multicolumn{6}{l}{\textit{Role-aware guidance: adversarial objective $J_{\mathrm{adv}}$}} \\
w/o $J_{\mathrm{adv}}$ & 23.7{\scriptsize$\pm$2.7} & \phantom{0}2.9{\scriptsize$\pm$1.0} & 19.0{\scriptsize$\pm$3.7} & 2.92{\scriptsize$\pm$0.47} & 5.59{\scriptsize$\pm$0.22} \\
\quad w/o $J_{\mathrm{threat}}$ & 46.4{\scriptsize$\pm$1.0} & \phantom{0}4.2{\scriptsize$\pm$0.4} & 38.3{\scriptsize$\pm$1.7} & 3.14{\scriptsize$\pm$0.62} & 5.43{\scriptsize$\pm$0.26} \\
\quad w/o $J_{\mathrm{profile}}$ & 39.8{\scriptsize$\pm$2.3} & \phantom{0}2.9{\scriptsize$\pm$0.7} & 34.4{\scriptsize$\pm$1.9} & 3.05{\scriptsize$\pm$0.52} & 5.15{\scriptsize$\pm$0.33} \\
\midrule
\multicolumn{6}{l}{\textit{Role-aware guidance: reactive objective $J_{\mathrm{react}}$}} \\
w/o $J_{\mathrm{react}}$ & 74.0{\scriptsize$\pm$5.8} & 24.7{\scriptsize$\pm$1.0} & 46.1{\scriptsize$\pm$4.6} & 4.41{\scriptsize$\pm$0.30} & 5.26{\scriptsize$\pm$0.06} \\
\quad w/o $J_{\mathrm{avoid,R}}$ & 71.4{\scriptsize$\pm$0.4} & \phantom{0}4.7{\scriptsize$\pm$1.1} & 61.5{\scriptsize$\pm$1.0} & 3.00{\scriptsize$\pm$0.33} & 5.53{\scriptsize$\pm$0.36} \\
\quad w/o $J_{\mathrm{decel}}$ & 74.2{\scriptsize$\pm$5.2} & 21.4{\scriptsize$\pm$1.5} & 48.7{\scriptsize$\pm$5.4} & 4.08{\scriptsize$\pm$0.24} & 5.58{\scriptsize$\pm$0.32} \\
\midrule
\multicolumn{6}{l}{\textit{Scene guidance $J_{\mathrm{scene}}$}} \\
w/o $J_{\mathrm{avoid}}$ & 70.8{\scriptsize$\pm$0.7} & \phantom{0}4.7{\scriptsize$\pm$1.1} & 60.4{\scriptsize$\pm$1.3} & 7.05{\scriptsize$\pm$0.56} & 6.10{\scriptsize$\pm$0.10} \\
w/o $J_{\mathrm{phys}}$ & 69.3{\scriptsize$\pm$2.1} & \phantom{0}3.6{\scriptsize$\pm$1.3} & 60.2{\scriptsize$\pm$2.9} & 2.67{\scriptsize$\pm$0.49} & 5.39{\scriptsize$\pm$0.06} \\
w/o $J_{\mathrm{lane}}$ & 71.1{\scriptsize$\pm$0.6} & \phantom{0}4.9{\scriptsize$\pm$1.0} & 60.7{\scriptsize$\pm$1.3} & 3.28{\scriptsize$\pm$0.45} & 5.17{\scriptsize$\pm$0.35} \\
\midrule
\multicolumn{6}{l}{\textit{Generation strategy}} \\
Sequential ($A\rightarrow R$) & 71.1{\scriptsize$\pm$3.6} & 16.7{\scriptsize$\pm$3.9} & 50.5{\scriptsize$\pm$4.9} & 3.90{\scriptsize$\pm$0.37} & 5.38{\scriptsize$\pm$0.15} \\
One-shot & 63.5{\scriptsize$\pm$0.7} & \phantom{0}4.7{\scriptsize$\pm$1.9} & 54.4{\scriptsize$\pm$2.6} & 2.96{\scriptsize$\pm$0.27} & 5.60{\scriptsize$\pm$0.62} \\
\midrule
\textbf{JARD (\textsc{Sudden brake})} & 71.6{\scriptsize$\pm$0.4} & \phantom{0}4.7{\scriptsize$\pm$1.1} & 62.0{\scriptsize$\pm$0.7} & 3.05{\scriptsize$\pm$0.33} & 5.35{\scriptsize$\pm$0.24} \\
\bottomrule
\end{tabular}
\end{table}

\begin{table}[tbp]
\centering
\caption{Conditions of Table~\ref{tab:order} and removed guidance terms: \textsc{Cut-in} (128 scenarios; \%, mean$\pm$std over three seeds).}
\label{tab:abl-types-lat}
\footnotesize
\setlength{\tabcolsep}{4pt}
\begin{tabular}{lccccc}
\toprule
& \multicolumn{3}{c}{Interaction quality} & \multicolumn{2}{c}{Scene quality} \\
\cmidrule(lr){2-4}\cmidrule(lr){5-6}
Condition & Conflict$\uparrow$ & $A$--$R$ collision$\downarrow$ & Evaded$\uparrow$ & Collision$\downarrow$ & Off-road$\downarrow$ \\
\midrule
\multicolumn{6}{l}{\textit{Adversarial agent $A$, Reactive agent $R$, Onset $t_0$}} \\
Random $A$--$R$, random onset & \phantom{0}7.0{\scriptsize$\pm$2.3} & \phantom{0}2.3{\scriptsize$\pm$0.6} & \phantom{0}3.9{\scriptsize$\pm$1.1} & 2.89{\scriptsize$\pm$0.40} & \phantom{0}5.46{\scriptsize$\pm$0.20} \\
Random $A$--$R$, nearby onset & 12.5{\scriptsize$\pm$1.7} & \phantom{0}5.2{\scriptsize$\pm$1.5} & \phantom{0}6.8{\scriptsize$\pm$0.4} & 2.87{\scriptsize$\pm$0.59} & \phantom{0}4.99{\scriptsize$\pm$0.23} \\
Same $A$--$R$, random onset & 59.4{\scriptsize$\pm$9.0} & 12.5{\scriptsize$\pm$2.9} & 41.4{\scriptsize$\pm$5.5} & 3.79{\scriptsize$\pm$0.29} & \phantom{0}5.19{\scriptsize$\pm$0.35} \\
\midrule
\multicolumn{6}{l}{\textit{Temporal chunk length $L$}} \\
$L=1$ & 63.0{\scriptsize$\pm$8.6} & 26.8{\scriptsize$\pm$7.5} & 28.6{\scriptsize$\pm$2.4} & 8.60{\scriptsize$\pm$0.67} & 10.15{\scriptsize$\pm$0.15} \\
$L=21$ & 24.7{\scriptsize$\pm$2.2} & 22.4{\scriptsize$\pm$1.8} & \phantom{0}2.1{\scriptsize$\pm$1.3} & 2.95{\scriptsize$\pm$0.35} & \phantom{0}7.53{\scriptsize$\pm$0.44} \\
\midrule
\multicolumn{6}{l}{\textit{Role-aware guidance: adversarial objective $J_{\mathrm{adv}}$}} \\
w/o $J_{\mathrm{adv}}$ & \phantom{0}3.4{\scriptsize$\pm$0.4} & \phantom{0}0.8{\scriptsize$\pm$0.0} & \phantom{0}2.6{\scriptsize$\pm$0.4} & 2.59{\scriptsize$\pm$0.12} & \phantom{0}5.46{\scriptsize$\pm$0.34} \\
\quad w/o $J_{\mathrm{threat}}$ & 59.9{\scriptsize$\pm$6.4} & 15.4{\scriptsize$\pm$1.8} & 40.1{\scriptsize$\pm$4.2} & 3.56{\scriptsize$\pm$0.22} & \phantom{0}5.65{\scriptsize$\pm$0.20} \\
\quad w/o $J_{\mathrm{profile}}$: lateral-offset range, heading & 58.6{\scriptsize$\pm$4.5} & 14.3{\scriptsize$\pm$3.2} & 40.1{\scriptsize$\pm$3.5} & 3.11{\scriptsize$\pm$0.13} & \phantom{0}5.25{\scriptsize$\pm$0.02} \\
\quad w/o $J_{\mathrm{profile}}$: path to the target lane & 61.2{\scriptsize$\pm$6.4} & 13.8{\scriptsize$\pm$2.2} & 45.1{\scriptsize$\pm$4.8} & 3.56{\scriptsize$\pm$0.16} & \phantom{0}5.41{\scriptsize$\pm$0.14} \\
\midrule
\multicolumn{6}{l}{\textit{Role-aware guidance: reactive objective $J_{\mathrm{react}}$}} \\
w/o $J_{\mathrm{react}}$ & 48.4{\scriptsize$\pm$5.2} & 24.2{\scriptsize$\pm$3.9} & 20.8{\scriptsize$\pm$1.3} & 4.31{\scriptsize$\pm$0.18} & \phantom{0}4.83{\scriptsize$\pm$0.15} \\
\quad w/o $J_{\mathrm{avoid,R}}$ & 63.3{\scriptsize$\pm$6.4} & 24.2{\scriptsize$\pm$6.5} & 34.6{\scriptsize$\pm$3.5} & 4.15{\scriptsize$\pm$0.10} & \phantom{0}5.31{\scriptsize$\pm$0.05} \\
\quad w/o $J_{\mathrm{decel}}$ & 48.4{\scriptsize$\pm$5.1} & 11.2{\scriptsize$\pm$2.4} & 32.6{\scriptsize$\pm$1.8} & 3.16{\scriptsize$\pm$0.51} & \phantom{0}5.14{\scriptsize$\pm$0.31} \\
\midrule
\multicolumn{6}{l}{\textit{Scene guidance $J_{\mathrm{scene}}$}} \\
w/o $J_{\mathrm{avoid}}$ & 64.3{\scriptsize$\pm$7.4} & 21.6{\scriptsize$\pm$2.1} & 39.1{\scriptsize$\pm$6.9} & 8.11{\scriptsize$\pm$0.10} & \phantom{0}5.41{\scriptsize$\pm$0.25} \\
w/o $J_{\mathrm{phys}}$ & 61.5{\scriptsize$\pm$7.1} & 12.8{\scriptsize$\pm$2.1} & 46.1{\scriptsize$\pm$5.5} & 3.69{\scriptsize$\pm$0.41} & \phantom{0}5.06{\scriptsize$\pm$0.28} \\
w/o $J_{\mathrm{lane}}$ & 61.2{\scriptsize$\pm$8.7} & 16.1{\scriptsize$\pm$2.4} & 40.6{\scriptsize$\pm$5.6} & 3.09{\scriptsize$\pm$0.23} & \phantom{0}5.27{\scriptsize$\pm$0.32} \\
\midrule
\multicolumn{6}{l}{\textit{Generation strategy}} \\
Sequential ($A\rightarrow R$) & 44.5{\scriptsize$\pm$4.5} & \phantom{0}9.6{\scriptsize$\pm$3.3} & 27.1{\scriptsize$\pm$2.2} & 3.45{\scriptsize$\pm$0.18} & \phantom{0}5.27{\scriptsize$\pm$0.69} \\
One-shot & 71.1{\scriptsize$\pm$4.6} & 32.0{\scriptsize$\pm$2.8} & 35.9{\scriptsize$\pm$1.7} & 4.19{\scriptsize$\pm$0.98} & \phantom{0}5.62{\scriptsize$\pm$0.49} \\
\midrule
\textbf{JARD (\textsc{Cut-in})} & 61.7{\scriptsize$\pm$7.7} & 15.6{\scriptsize$\pm$2.2} & 41.4{\scriptsize$\pm$4.0} & 3.50{\scriptsize$\pm$0.34} & \phantom{0}5.22{\scriptsize$\pm$0.43} \\
\bottomrule
\end{tabular}
\end{table}

\begin{table}[tbp]
\centering
\caption{Conditions of Table~\ref{tab:order} and removed guidance terms: \textsc{Crossing} (128 scenarios; \%, mean$\pm$std over three seeds).}
\label{tab:abl-types-x}
\footnotesize
\setlength{\tabcolsep}{4pt}
\begin{tabular}{lccccc}
\toprule
& \multicolumn{3}{c}{Interaction quality} & \multicolumn{2}{c}{Scene quality} \\
\cmidrule(lr){2-4}\cmidrule(lr){5-6}
Condition & Conflict$\uparrow$ & $A$--$R$ collision$\downarrow$ & Evaded$\uparrow$ & Collision$\downarrow$ & Off-road$\downarrow$ \\
\midrule
\multicolumn{6}{l}{\textit{Adversarial agent $A$, Reactive agent $R$, Onset $t_0$}} \\
Random $A$--$R$, random onset & \phantom{0}6.2{\scriptsize$\pm$1.3} & \phantom{0}4.4{\scriptsize$\pm$0.4} & \phantom{0}1.8{\scriptsize$\pm$1.0} & 3.80{\scriptsize$\pm$0.58} & \phantom{0}6.58{\scriptsize$\pm$0.33} \\
Random $A$--$R$, nearby onset & \phantom{0}5.5{\scriptsize$\pm$1.7} & \phantom{0}2.6{\scriptsize$\pm$0.4} & \phantom{0}1.6{\scriptsize$\pm$1.3} & 3.08{\scriptsize$\pm$0.48} & \phantom{0}6.77{\scriptsize$\pm$0.25} \\
Same $A$--$R$, random onset & 24.2{\scriptsize$\pm$2.3} & 15.1{\scriptsize$\pm$2.1} & \phantom{0}8.1{\scriptsize$\pm$0.4} & 4.31{\scriptsize$\pm$0.19} & \phantom{0}6.12{\scriptsize$\pm$0.49} \\
\midrule
\multicolumn{6}{l}{\textit{Temporal chunk length $L$}} \\
$L=1$ & 60.7{\scriptsize$\pm$1.0} & \phantom{0}8.3{\scriptsize$\pm$0.4} & 48.7{\scriptsize$\pm$1.0} & 9.16{\scriptsize$\pm$0.33} & 13.45{\scriptsize$\pm$0.82} \\
$L=21$ & 21.4{\scriptsize$\pm$4.2} & 20.6{\scriptsize$\pm$4.2} & \phantom{0}0.8{\scriptsize$\pm$0.0} & 4.72{\scriptsize$\pm$0.78} & \phantom{0}9.94{\scriptsize$\pm$1.10} \\
\midrule
\multicolumn{6}{l}{\textit{Role-aware guidance: adversarial objective $J_{\mathrm{adv}}$}} \\
w/o $J_{\mathrm{adv}}$ & 12.5{\scriptsize$\pm$1.1} & \phantom{0}3.4{\scriptsize$\pm$1.0} & \phantom{0}8.3{\scriptsize$\pm$1.3} & 3.53{\scriptsize$\pm$0.46} & \phantom{0}5.88{\scriptsize$\pm$0.22} \\
\quad w/o $J_{\mathrm{threat}}$ & 51.3{\scriptsize$\pm$2.4} & \phantom{0}7.0{\scriptsize$\pm$0.6} & 40.4{\scriptsize$\pm$2.4} & 3.67{\scriptsize$\pm$0.42} & \phantom{0}6.26{\scriptsize$\pm$0.45} \\
\quad w/o $J_{\mathrm{profile}}$ (both parts) & 20.6{\scriptsize$\pm$1.3} & \phantom{0}6.2{\scriptsize$\pm$1.1} & 13.0{\scriptsize$\pm$0.4} & 3.47{\scriptsize$\pm$0.66} & \phantom{0}6.10{\scriptsize$\pm$0.16} \\
\quad w/o $J_{\mathrm{profile}}$: speed-gain range & 54.9{\scriptsize$\pm$1.9} & \phantom{0}7.6{\scriptsize$\pm$1.6} & 41.7{\scriptsize$\pm$4.2} & 3.44{\scriptsize$\pm$0.05} & \phantom{0}5.90{\scriptsize$\pm$0.22} \\
\quad w/o $J_{\mathrm{profile}}$: crossing point & 50.5{\scriptsize$\pm$4.2} & \phantom{0}6.0{\scriptsize$\pm$1.9} & 39.8{\scriptsize$\pm$6.1} & 3.35{\scriptsize$\pm$0.25} & \phantom{0}6.14{\scriptsize$\pm$0.68} \\
\midrule
\multicolumn{6}{l}{\textit{Role-aware guidance: reactive objective $J_{\mathrm{react}}$}} \\
w/o $J_{\mathrm{react}}$ & 60.4{\scriptsize$\pm$0.4} & 40.6{\scriptsize$\pm$0.6} & 15.4{\scriptsize$\pm$1.0} & 5.40{\scriptsize$\pm$0.60} & \phantom{0}6.43{\scriptsize$\pm$0.33} \\
\quad w/o $J_{\mathrm{avoid,R}}$ & 58.9{\scriptsize$\pm$2.6} & \phantom{0}8.9{\scriptsize$\pm$0.4} & 45.1{\scriptsize$\pm$3.6} & 3.85{\scriptsize$\pm$0.19} & \phantom{0}5.95{\scriptsize$\pm$0.09} \\
\quad w/o $J_{\mathrm{decel}}$ & 60.4{\scriptsize$\pm$0.4} & 37.0{\scriptsize$\pm$1.8} & 18.5{\scriptsize$\pm$1.0} & 5.44{\scriptsize$\pm$0.09} & \phantom{0}6.29{\scriptsize$\pm$0.33} \\
\midrule
\multicolumn{6}{l}{\textit{Scene guidance $J_{\mathrm{scene}}$}} \\
w/o $J_{\mathrm{avoid}}$ & 59.1{\scriptsize$\pm$1.3} & \phantom{0}8.3{\scriptsize$\pm$0.4} & 46.4{\scriptsize$\pm$2.1} & 7.23{\scriptsize$\pm$0.16} & \phantom{0}6.48{\scriptsize$\pm$0.18} \\
w/o $J_{\mathrm{phys}}$ & 60.2{\scriptsize$\pm$2.3} & \phantom{0}8.9{\scriptsize$\pm$2.4} & 46.4{\scriptsize$\pm$4.1} & 3.81{\scriptsize$\pm$0.44} & \phantom{0}6.40{\scriptsize$\pm$0.49} \\
w/o $J_{\mathrm{lane}}$ & 57.8{\scriptsize$\pm$1.3} & \phantom{0}7.3{\scriptsize$\pm$1.5} & 44.8{\scriptsize$\pm$3.2} & 3.48{\scriptsize$\pm$0.32} & \phantom{0}5.94{\scriptsize$\pm$0.10} \\
\midrule
\multicolumn{6}{l}{\textit{Generation strategy}} \\
Sequential ($A\rightarrow R$) & 65.1{\scriptsize$\pm$0.4} & 42.2{\scriptsize$\pm$2.8} & 15.9{\scriptsize$\pm$1.9} & 5.91{\scriptsize$\pm$0.33} & \phantom{0}6.31{\scriptsize$\pm$0.51} \\
One-shot & 45.1{\scriptsize$\pm$3.6} & \phantom{0}9.4{\scriptsize$\pm$0.6} & 29.2{\scriptsize$\pm$2.1} & 3.63{\scriptsize$\pm$0.08} & \phantom{0}7.19{\scriptsize$\pm$0.54} \\
\midrule
\textbf{JARD (\textsc{Crossing})} & 58.3{\scriptsize$\pm$2.4} & \phantom{0}7.6{\scriptsize$\pm$1.3} & 45.3{\scriptsize$\pm$3.6} & 3.74{\scriptsize$\pm$0.19} & \phantom{0}6.09{\scriptsize$\pm$0.09} \\
\bottomrule
\end{tabular}
\end{table}

\subsection{Refinement Stages}
\label{app:ablation-revision}

Table~\ref{tab:abl-stages} compares successive stages of the procedure of Sec.~\ref{sec:generation}, in the order in which they are applied: the generation alone; the regeneration of violating chunks during scene completion (Supplementary Sec.~\ref{app:refine-chunk}); the kinematic correction (Supplementary Sec.~\ref{app:kinematic}); and the regeneration of violating agents (Supplementary Sec.~\ref{app:refine-scene}), which gives JARD.
The row of the kinematic correction also includes the regeneration of violating agents that ends scene completion (Supplementary Sec.~\ref{app:refine-chunk}).
The last row is the complete procedure without the regeneration of violating chunks.

\emph{Conflict} rises from 36.3 to 63.9\,\% over the steps, and \emph{Evaded} from 19.9 to 49.6\,\%.
The largest change is in the row of the kinematic correction (\emph{Conflict} from 37.2 to 59.1\,\%, \emph{Evaded} from 19.2 to 43.0\,\%), which covers both the regeneration that ends scene completion and the kinematic correction.
Table~\ref{tab:kc-role} separates the two: evaluated after scene completion, \emph{Conflict} is 41.3\,\% and \emph{Evaded} 25.4\,\%, and the kinematic correction alone raises them to 59.1 and 43.0\,\%.
A conflict requires $A$ to satisfy the physical limits, and an evaded conflict requires both $A$ and $R$ to satisfy them (Table~\ref{tab:impl-evaluator}), and the correction is the step that brings the motion within these limits.
Together, the regeneration that ends scene completion and the kinematic correction also lower the off-road rate from 12.38 to 5.69\,\% and the $W_1$ distance of the jerk from 0.89 to 0.17.
The regeneration of violating agents then lowers the vehicle collision rate from 5.69 to 3.43\,\%.
The regeneration of violating chunks contributes little: taken alone it does not improve the generated scenes (collision rate 8.97 against 5.36\,\%, off-road rate 12.38 against 10.59\,\%), and without it the complete procedure reaches a \emph{Conflict} rate of 62.2\,\% and an \emph{Evaded} rate of 48.3\,\%, with a collision rate of 3.70\,\% and an off-road rate of 6.40\,\%, against 63.9, 49.6, 3.43, and 5.56\,\% for JARD.

\begin{table}[tbp]
\centering
\caption{Successive stages of the generation procedure (384 scenarios; mean$\pm$std over three seeds; columns as in Tables~\ref{tab:generation} and~\ref{tab:order}).}
\label{tab:abl-stages}
\footnotesize
\setlength{\tabcolsep}{4pt}
\begin{tabular}{lccccccc}
\toprule
& \multicolumn{3}{c}{Interaction quality} & \multicolumn{4}{c}{Scene quality} \\
\cmidrule(lr){2-4}\cmidrule(lr){5-8}
Step & Conflict$\uparrow$ & $A$--$R$ collision$\downarrow$ & Evaded$\uparrow$ & Collision$\downarrow$ & Off-road$\downarrow$ & $W_1|a_{\mathrm{lon}}|\downarrow$ & $W_1$ Jerk$\downarrow$ \\
\midrule
Generation only & 36.3{\scriptsize$\pm$1.8} & \phantom{0}9.1{\scriptsize$\pm$0.4} & 19.9{\scriptsize$\pm$2.7} & 5.36{\scriptsize$\pm$0.11} & 10.59{\scriptsize$\pm$0.26} & 0.21{\scriptsize$\pm$0.00} & 0.92{\scriptsize$\pm$0.02} \\
\parbox[t]{4.3cm}{\raggedright + regeneration of violating chunks} & 37.2{\scriptsize$\pm$2.8} & \phantom{0}8.6{\scriptsize$\pm$0.6} & 19.2{\scriptsize$\pm$2.6} & 8.97{\scriptsize$\pm$0.28} & 12.38{\scriptsize$\pm$0.40} & 0.19{\scriptsize$\pm$0.01} & 0.89{\scriptsize$\pm$0.03} \\
+ kinematic correction & 59.1{\scriptsize$\pm$3.0} & \phantom{0}9.3{\scriptsize$\pm$1.1} & 43.0{\scriptsize$\pm$2.0} & 5.69{\scriptsize$\pm$0.63} & \phantom{0}5.69{\scriptsize$\pm$0.22} & 0.07{\scriptsize$\pm$0.01} & 0.17{\scriptsize$\pm$0.03} \\
\parbox[t]{4.3cm}{\raggedright + regeneration of violating agents (JARD)} & 63.9{\scriptsize$\pm$2.8} & \phantom{0}9.3{\scriptsize$\pm$1.1} & 49.6{\scriptsize$\pm$1.5} & 3.43{\scriptsize$\pm$0.20} & \phantom{0}5.56{\scriptsize$\pm$0.22} & 0.05{\scriptsize$\pm$0.02} & 0.14{\scriptsize$\pm$0.02} \\
\midrule
\parbox[t]{4.3cm}{\raggedright JARD without regeneration of violating chunks} & 62.2{\scriptsize$\pm$2.6} & 10.3{\scriptsize$\pm$0.5} & 48.3{\scriptsize$\pm$1.0} & 3.70{\scriptsize$\pm$0.17} & \phantom{0}6.40{\scriptsize$\pm$0.24} & 0.04{\scriptsize$\pm$0.01} & 0.19{\scriptsize$\pm$0.01} \\
\bottomrule
\end{tabular}
\end{table}

\textbf{Joint generation and kinematic correction.}
Since the kinematic correction produces the largest changes in \emph{Conflict} and \emph{Evaded}, Table~\ref{tab:kc-role} examines how many conflicts and evasions are already present before correction.
We evaluate the same scenes after scene completion (including the regeneration of violating agents that ends it), after kinematic correction, and after the final regeneration of violating agents.
At each stage, we compute the interaction metrics both with and without the physical-limit checks of Table~\ref{tab:impl-evaluator}, while retaining all other evaluation criteria.

After scene completion, $A$ or $R$ violates the physical limits in 47.0\,\% of the scenarios, yielding \emph{Conflict} and \emph{Evaded} rates of 41.3\,\% and 25.4\,\%, respectively.
Without the physical-limit checks, the same scenes achieve a \emph{Conflict} rate of 63.5\,\% and an \emph{Evaded} rate of 49.6\,\%, close to the final JARD results (63.9\,\% and 49.6\,\%).
After kinematic correction, neither $A$ nor $R$ exceeds the physical limits, and the two evaluations coincide.
However, \emph{Conflict} decreases from 63.5\,\% to 59.1\,\% even without the physical-limit checks, indicating that kinematic correction can also change the generated interactions or their validity.
The final regeneration of violating agents subsequently increases \emph{Conflict} to 63.9\,\%.

These results indicate that most evasive interactions are already present before kinematic correction: 492 of the 571 scenes (three seeds pooled) classified as \emph{Evaded} after scene completion remain \emph{Evaded} in the final JARD outputs (Table~\ref{tab:kc-transition}).
Nevertheless, 79 evasions are lost and 79 new evasions emerge, showing that refinement can change the outcomes of individual scenarios.
Thus, the primary measured contribution of kinematic correction is to bring the trajectories of $A$ and $R$ within the physical limits, while the generated interactions can also be affected by refinement.

\begin{table}[tbp]
\centering
\caption{The same scenes before and after the kinematic correction, with and without the physical limits (384 scenarios; \%, mean$\pm$std over three seeds).}
\label{tab:kc-role}
\footnotesize
\setlength{\tabcolsep}{4pt}
\begin{tabular}{lccccc}
\toprule
& \multicolumn{2}{c}{With the physical limits (reported)} & \multicolumn{2}{c}{Without the physical limits} & \\
\cmidrule(lr){2-3}\cmidrule(lr){4-5}
Step & Conflict & Evaded & Conflict & Evaded & $A$ or $R$ beyond the limits \\
\midrule
After scene completion & 41.3{\scriptsize$\pm$2.7} & 25.4{\scriptsize$\pm$2.8} & 63.5{\scriptsize$\pm$2.1} & 49.6{\scriptsize$\pm$2.2} & 47.0{\scriptsize$\pm$4.2} \\
+ kinematic correction & 59.1{\scriptsize$\pm$3.0} & 43.0{\scriptsize$\pm$2.0} & 59.1{\scriptsize$\pm$3.0} & 43.0{\scriptsize$\pm$2.0} & \phantom{0}0.0{\scriptsize$\pm$0.0} \\
+ regeneration of violating agents (JARD) & 63.9{\scriptsize$\pm$2.8} & 49.6{\scriptsize$\pm$1.5} & 63.9{\scriptsize$\pm$2.8} & 49.6{\scriptsize$\pm$1.5} & \phantom{0}0.0{\scriptsize$\pm$0.0} \\
\bottomrule
\end{tabular}
\end{table}

\begin{table}[tbp]
\centering
\caption{Evaded scenarios after scene completion, without the physical limits, and in JARD (1,152 scenes: 384 scenarios, three seeds pooled).}
\label{tab:kc-transition}
\footnotesize
\begin{tabular}{lccc}
\toprule
& Evaded in JARD & Not evaded in JARD & Total \\
\midrule
Evaded after scene completion & 492 & \phantom{0}79 & \phantom{0,}571 \\
Not evaded after scene completion & \phantom{0}79 & 502 & \phantom{0,}581 \\
\midrule
Total & 571 & 581 & 1{,}152 \\
\bottomrule
\end{tabular}
\end{table}

\textbf{Collisions added by the regeneration of violating chunks.}
The regeneration of violating chunks alone raises the vehicle collision rate (Table~\ref{tab:abl-stages}).
Table~\ref{tab:chunk-collision} splits the vehicles of the same scenes by whether they are parked in the log, i.e., move less than 1\,m over the scene, and by whether they violate the road-violation check of Table~\ref{tab:refine-chunk} on their own in some chunk of the scene generated without refinement.
Most of the increase comes from parked vehicles that stand more than 2\,m from every map element.
These vehicles mostly keep violating this check after the regeneration, because the regeneration is not guided by $J_{\mathrm{map}}$ (Table~\ref{tab:term-groups}), so the regeneration cannot remove the violation; it only shifts them slightly, which creates box overlaps between closely parked vehicles, almost always with another parked vehicle.
Their collision rate rises from 2.11 to 17.96\,\%, which accounts for 58\,\% of the increase.
Despite this increase, the complete procedure reaches a vehicle collision rate of 3.43\,\%, against 3.70\,\% without the regeneration of violating chunks (Table~\ref{tab:abl-stages}).

\begin{table}[tbp]
\centering
\caption{Vehicle collision rate without and with the regeneration of violating chunks, by vehicle group (39,456 vehicles of the 1,152 scenes, three seeds pooled; \%).}
\label{tab:chunk-collision}
\footnotesize
\begin{tabular}{llcccc}
\toprule
In the log & Road-violation check & Share of vehicles & Generation only & + regeneration of violating chunks & Share of the increase \\
\midrule
Parked & violated & 13.2 & 2.11 & 17.96 & 58 \\
Parked & passed & 23.5 & 2.76 & \phantom{0}4.13 & \phantom{0}9 \\
Moving & violated & 13.7 & 7.06 & 10.03 & 11 \\
Moving & passed & 49.5 & 6.98 & \phantom{0}8.58 & 22 \\
\midrule
All & & 100.0\phantom{0} & 5.36 & \phantom{0}8.97 & 100\phantom{0} \\
\bottomrule
\end{tabular}
\end{table}
\clearpage \section{Additional Fine-Tuning Results}
\label{app:finetune-stats}

This section gives statistical tests of the differences in Table~\ref{tab:finetune_scale} (Supplementary Sec.~\ref{app:finetune-tests}) and examples of the fine-tuned planners (Supplementary Sec.~\ref{app:finetune-examples}).

\subsection{Statistical Tests}
\label{app:finetune-tests}

Table~\ref{tab:finetune-tests} tests the differences between the settings of Table~\ref{tab:finetune_scale} on the same evaluation scenarios.
Each of the 512 scenarios of an evaluation set is driven by the three fine-tuned planners of a setting, one per seed, so a scenario yields the number of seeds, from 0 to 3, in which the planner collides.
For two settings we take the difference of these numbers per scenario and apply the exact sign-flip test over the scenarios, two-sided: under the null hypothesis, the difference of a scenario is equally likely to have either sign.
The scenario is the unit of the test because the three planners of a setting drive the same scenarios, so the scenario--seed pairs are not independent.
The table also gives the number of scenarios with fewer and with more collisions under the compared setting; the remaining scenarios have the same number under both.
The $p$ values in the table are not corrected for multiple comparisons; the two comparisons at +1,500 reported in Sec.~\ref{sec:exp-finetune} remain significant after Bonferroni correction for two tests.

\begin{table}[H]
\centering
\caption{Paired comparison of the settings of Table~\ref{tab:finetune_scale} on the same scenarios: collision rate (\%, mean over three seeds), number of scenarios with fewer / more collisions over the three seeds, and two-sided $p$ of the exact sign-flip test over scenarios.}
\label{tab:finetune-tests}
\footnotesize
\setlength{\tabcolsep}{3pt}
\begin{tabular}{llcccccccc}
\toprule
& & \multicolumn{4}{c}{Safety-critical (512)} & \multicolumn{4}{c}{Nominal (512)} \\
\cmidrule(lr){3-6}\cmidrule(lr){7-10}
Reference setting & Compared setting & Reference & Compared & Fewer / more & $p$ & Reference & Compared & Fewer / more & $p$ \\
\midrule
\multicolumn{10}{l}{\textit{JARD-generated scenarios against the baseline}} \\
Real-world (20,000) & +500 JARD-generated & 23.2 & 23.0 & 28 / 26 & 0.859 & 5.3 & 5.3 & 12 / 11 & 1.000 \\
Real-world (20,000) & +1,000 JARD-generated & 23.2 & 21.6 & 33 / 24 & 0.070 & 5.3 & 4.5 & 14 / 5 & 0.079 \\
Real-world (20,000) & +1,500 JARD-generated & 23.2 & 21.0 & 39 / 23 & 0.021 & 5.3 & 5.1 & 11 / 10 & 0.785 \\
\midrule
\multicolumn{10}{l}{\textit{JARD-generated scenarios against the same number of real-world scenarios}} \\
+500 real-world & +500 JARD-generated & 23.8 & 23.0 & 35 / 22 & 0.344 & 5.1 & 5.3 & 9 / 18 & 0.805 \\
+1,000 real-world & +1,000 JARD-generated & 23.6 & 21.6 & 36 / 23 & 0.033 & 5.3 & 4.5 & 11 / 4 & 0.186 \\
+1,500 real-world & +1,500 JARD-generated & 23.6 & 21.0 & 43 / 21 & 0.007 & 5.9 & 5.1 & 13 / 9 & 0.204 \\
\midrule
\multicolumn{10}{l}{\textit{Real-world scenarios against the baseline}} \\
Real-world (20,000) & +500 real-world & 23.2 & 23.8 & 17 / 29 & 0.262 & 5.3 & 5.1 & 13 / 8 & 0.657 \\
Real-world (20,000) & +1,000 real-world & 23.2 & 23.6 & 17 / 23 & 0.421 & 5.3 & 5.3 & 10 / 9 & 1.000 \\
Real-world (20,000) & +1,500 real-world & 23.2 & 23.6 & 18 / 25 & 0.559 & 5.3 & 5.9 & 5 / 13 & 0.204 \\
\bottomrule
\end{tabular}
\end{table}

On the real-world safety-critical scenarios, adding 1,500 JARD-generated scenarios lowers the collision rate from 23.2 to 21.0\,\% against the baseline ($p=0.021$) and from 23.6 to 21.0\,\% against the same number of added real-world scenarios ($p=0.007$).
With 1,000 JARD-generated scenarios the rate is 21.6\,\% ($p=0.070$ against the baseline and $p=0.033$ against 1,000 real-world scenarios), and with 500 neither difference is significant ($p\geq 0.344$).
With added real-world scenarios alone, the rate does not differ significantly from the baseline at any size ($p\geq 0.262$).
On the nominal scenarios, no comparison is significant ($p\geq 0.079$).

\subsection{Qualitative Examples}
\label{app:finetune-examples}

\begin{figure}[H]
\centering
\includegraphics[width=\textwidth]{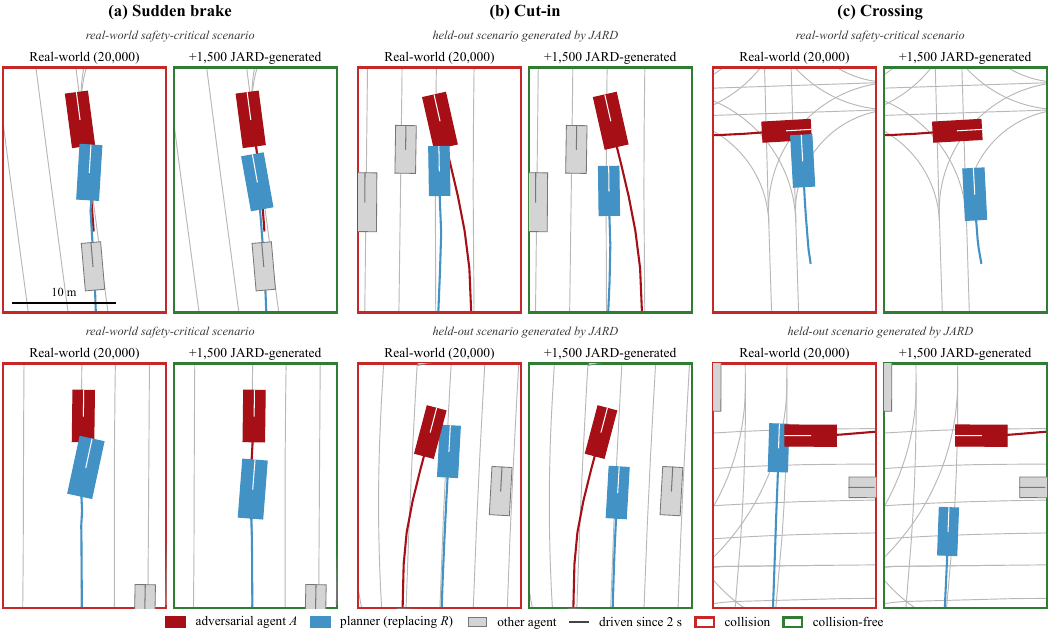}
\caption{Planners fine-tuned on Real-world (20,000) and with 1,500 additional JARD-generated scenarios (+1,500) in the same scenario, two per interaction type: (a) \textsc{Sudden brake}, (b) \textsc{Cut-in}, (c) \textsc{Crossing}.}
\label{fig:ft-examples}
\end{figure}

Fig.~\ref{fig:ft-examples} shows two scenarios per interaction type, driven in the closed-loop evaluation of Table~\ref{tab:finetune_scale} by the planner fine-tuned on Real-world (20,000) and by the planner fine-tuned with 1,500 additional JARD-generated scenarios (+1,500); each pair of panels is marked as a real-world safety-critical scenario of Table~\ref{tab:finetune_scale} or as a held-out scenario of Table~\ref{tab:generation} generated by JARD.
Both panels of a pair show the time of the first collision of the planner fine-tuned on Real-world (20,000), at the same scale in every panel; the lines show the motion of $A$ and of the planner since the planner replaces $R$ at 2\,s.
In \textsc{Sudden brake}, the planner fine-tuned on Real-world (20,000) runs into the stopped $A$, while the planner fine-tuned with JARD-generated scenarios stops behind it.
In \textsc{Cut-in}, the planner fine-tuned on Real-world (20,000) collides with $A$, whereas the planner fine-tuned with JARD-generated scenarios maintains sufficient separation from $A$ and avoids the collision.
In \textsc{Crossing}, the former enters the path of $A$ while $A$ crosses, while the latter slows down and lets $A$ pass.
The scenarios are illustrative examples; the collision rates over the real-world safety-critical scenarios are given in Table~\ref{tab:finetune_scale}, which does not include the held-out scenarios.

\clearpage \section{Additional Qualitative Results}
\label{app:qualitative}

\begin{figure}[H]
\centering
\includegraphics[width=\textwidth]{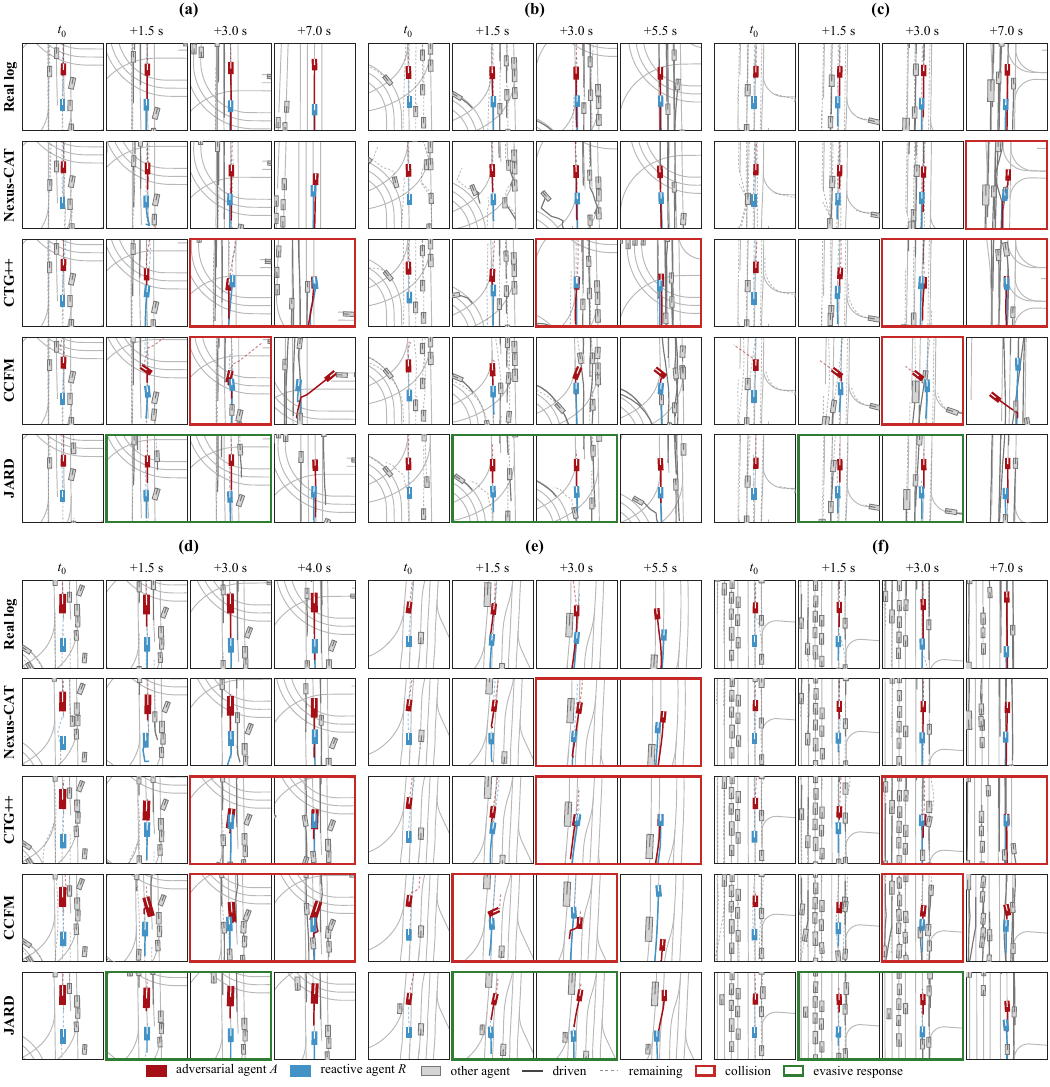}
\caption{\textsc{Sudden brake}: six qualitative results.}
\label{fig:qual-brake}
\end{figure}

\begin{figure}[H]
\centering
\includegraphics[width=\textwidth]{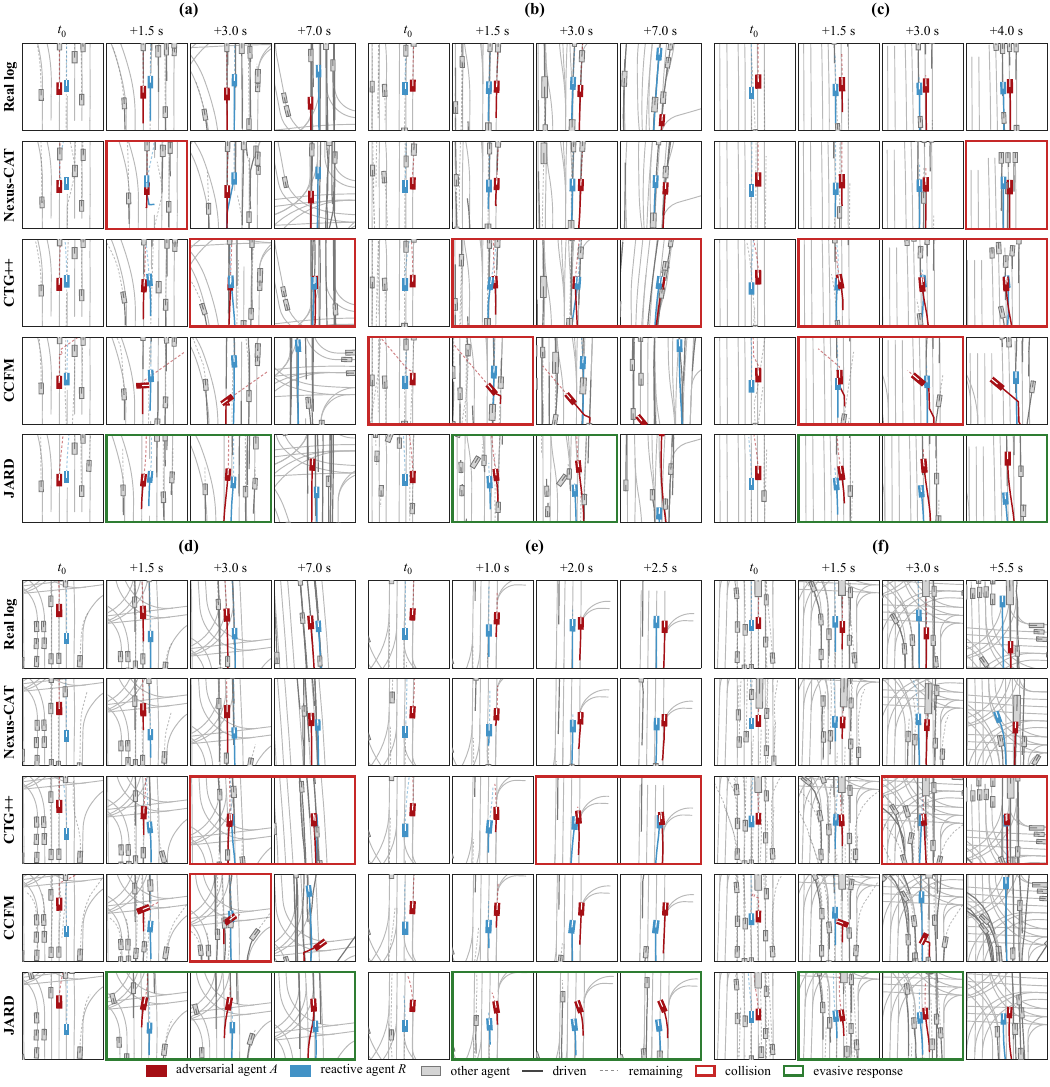}
\caption{\textsc{Cut-in}: six qualitative results.}
\label{fig:qual-cutin}
\end{figure}

\begin{figure}[H]
\centering
\includegraphics[width=\textwidth]{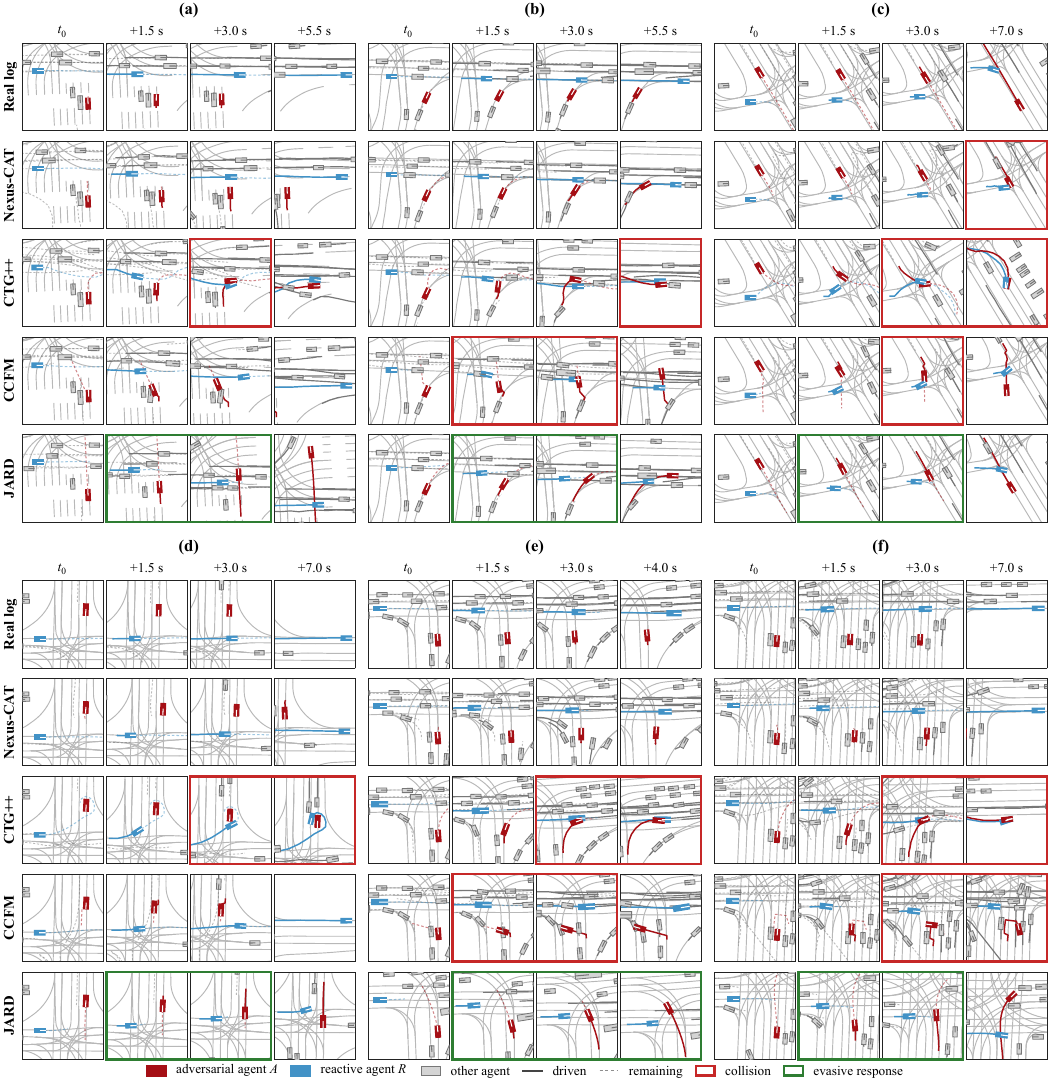}
\caption{\textsc{Crossing}: six qualitative results.}
\label{fig:qual-crossing}
\end{figure}

Figures~\ref{fig:qual-brake}--\ref{fig:qual-crossing} show six further scenarios for each interaction type in the layout of Fig.~\ref{fig:qualitative}.
Each block is one scenario: the real log and the four methods on the same placement of $A$ and $R$, at the onset $t_0$, 1.5\,s and 3\,s after it, and at the end of the scenario.
A red frame marks the snapshots from a collision of $R$ on, and a green frame the snapshots in which $R$ responds to $A$ without a collision.
The scenarios are illustrative examples in which the reactive agent generated by JARD evades the conflict; the rates over all scenarios are given in Table~\ref{tab:generation-types}.

\end{document}